\documentclass{article}

\PassOptionsToPackage{numbers,sort&compress}{natbib}
\usepackage[preprint]{neurips_2026}
\usepackage{booktabs}
\usepackage{float}
\usepackage{tabularx}
\usepackage{array}
\usepackage{ragged2e}

\newcolumntype{Y}{>{\RaggedRight\arraybackslash}X}
\newcolumntype{P}[1]{>{\RaggedRight\arraybackslash}p{#1}}
\usepackage[utf8]{inputenc}
\usepackage[T1]{fontenc}
\usepackage[hidelinks]{hyperref}
\usepackage{embedfile}
\usepackage{url}
\usepackage{changes}

\definechangesauthor[name=XCN, color=red]{xcn}
\definechangesauthor[name=SHS, color=blue]{shs}

\usepackage{amsfonts}
\usepackage{amsmath}
\usepackage{nicefrac}
\usepackage{microtype}
\usepackage{xcolor}
\usepackage{graphicx}
\usepackage{subcaption}
\usepackage{multirow}
\usepackage{wrapfig}
\usepackage{amssymb}
\usepackage{pifont}
\usepackage{longtable}
\usepackage{morefloats}
\usepackage{rotating}
\usepackage{makecell}
\extrafloats{100}

\usepackage{array}
\usepackage{ragged2e}

\usepackage{enumitem}

\newcolumntype{L}[1]{>{\RaggedRight\arraybackslash}p{#1}}

\usepackage{xspace}
\newcommand{\EndOfPhaseReturn}{EoP\xspace}
\newcommand{\FinalReturn}{FR\xspace}

\newcommand{\EndOfPhaseReturnM}{\mathrm{EoP}}
\newcommand{\FinalReturnM}{\mathrm{FR}}

\newcommand{\TIL}{task-aware}
\newcommand{\CIL}{task-unaware}
\newcommand{\LL}{task-agnostic}
\newcommand{\CR}{cumulative-reward}
\newcommand{\DR}{disjoint-reward}
\newcommand{\DI}{environment-shift}
\newcommand{\BenchName}{ShiftBench}
\newcommand{\MINATAR}{MinAtar}

\makeatother

\title{\BenchName{}: Why the Type of Shift Matters in Continual Reinforcement Learning}

\author{%
  Haosen Shi$^{1}$, 
Changnan Xiao$^{2}$, 
Sinno Jialin Pan$^{1}$, \\
$^1$\textmd{The Chinese University of Hong Kong}
$^2$\textmd{ChangnXX.github.io}\\
 \texttt{\{haosen.shi.ai@link, sinnopan@\}.cuhk.edu.hk}\\
 \texttt{changnanxiao@gmail.com}
}

\begin{document}

\maketitle
\begin{abstract}
Continual reinforcement learning agents face distinct forms of non-stationarity, from changing reward objectives to shifting environment dynamics and cross-game transitions. Existing benchmarks often conflate what changes across tasks with the task information provided to the agent, leaving it unclear which factor accounts for observed performance differences. We introduce \BenchName{}, a diagnostic benchmark that isolates these two dimensions on a shared recurrent Q-learning backbone. \BenchName{} pairs four fixed task streams (the \CR{}, \DR{}, and \DI{} Craftax streams and a recurring \MINATAR{} stream) with three task-information protocols (\TIL{}, \CIL{}, and \LL{}). Across this grid, we evaluate replay-based, parameter-based, and option- and skill-guided methods under a unified training and evaluation pipeline. Diagnostic comparisons indicate that method rankings do not transfer reliably across shift types, and that providing task identifiers can improve final performance under one shift while degrading it under another. Rankings also depend on evaluation design, reversing between immediate phase-end performance and final return as well as under different weightings of repeated tasks. \BenchName{} provides a controlled foundation for diagnosing how continual reinforcement learning methods respond to distinct shifts, information regimes, and evaluation choices.
\end{abstract}

\section{Introduction}
\label{sec:introduction}

A central diagnostic question in continual reinforcement learning is \emph{what changes over the agent's lifetime}~\citep{ring1994continual,khetarpal2022towards,abel2024definition,silver2025welcome}. In a survival environment, adding a new rewarded objective such as drinking water alongside an existing one such as gathering wood requires the agent to acquire new skills while preserving prior ones and balancing competing goals under a finite horizon. If drinking water instead replaces gathering wood as the sole rewarded activity, the agent has no immediate incentive to maintain the earlier skill, even though it may be evaluated on it later. Alternatively, the reward function may remain fixed while the environment shifts from a dense forest to a sparsely wooded plain, increasing the exploration burden without altering the objective. At the extreme, the agent may switch between entirely different games, such as controlling a paddle to break bricks and guiding a character across traffic. Because these forms of non-stationarity stress distinct failure modes across catastrophic forgetting~\citep{mccloskey1989catastrophic}, interference, plasticity, and exploration~\citep{parisi2019continual,wang2024comprehensive}, a method that performs well under one shift cannot be assumed to retain its advantage under another.

How an agent handles a given shift also depends on the task information it receives when the distribution changes.
When one rewarded objective replaces another, an agent given a task identifier can condition its policy on that signal to separate conflicting behaviors. 
When distinct reward functions share the same observation space, opposing optimal actions create direct interference unless the agent can disambiguate the active task~\citep{kessler2022same}.
An agent told only that a task boundary has occurred knows when to reset exploration or consolidate parameters, yet receives no cue about which behavior to select.  
Without either signal, the agent can still exploit observations and episode endings, while reward feedback can shape subsequent behavior. A single policy may even succeed on multiple tasks without identifying them in advance.

Existing continual reinforcement learning benchmarks do not systematically separate these two dimensions. Continual World~\citep{wolczyk2021continual} and COOM~\citep{tomilin2023coom} evaluate structured task sequences, and COOM further distinguishes objective changes from environment changes, yet both operate primarily with announced task boundaries under \TIL{} settings. Other suites, including MEAL~\citep{tomilin2025meal} and Continual NavBench~\citep{kobanda2025continual}, target specialized multi-agent or offline navigation domains under \TIL{} protocols. CORA~\citep{powers2022cora} spans multiple domains and information assumptions, but couples those assumptions to individual methods by running CLEAR~\citep{rolnick2019experience} without boundary signals while granting them to elastic weight consolidation (EWC)~\citep{kirkpatrick2017overcoming}. Because prior benchmarks rarely evaluate the same methods across distinct shift types under matched information protocols, it remains unclear whether observed performance differences reflect algorithmic properties, shift characteristics, or task-information access. Multi-task and procedural suites such as Meta-World~\citep{yu2020meta} and Procgen~\citep{cobbe2020leveraging} test task diversity or generalization across levels, but do not cross sequential shift types with task-information protocols.

We introduce \BenchName{} to provide a controlled diagnostic foundation that separates shift type from task information on a shared recurrent PQN~\citep{pqn} backbone. \BenchName{} crosses four fixed task streams with three task-information protocols. Three Craftax~\citep{matthews2024craftax} streams cover the \CR{} setting (where active objectives accumulate), the \DR{} setting (where one target replaces another), and the \DI{} setting (where the starting floor changes under a fixed reward function), while a fourth stream built on \MINATAR{}~\citep{young2019minatar} tests cross-game switching with repeated visits. Each stream runs under three protocols in which the agent receives both training boundaries and phase identifiers (\TIL{}), boundaries alone (\CIL{}), or neither signal (\LL{}). Across this grid, we evaluate replay-based, parameter-based, and option- and skill-guided exploration methods under a unified pipeline that records each policy's immediate end-of-phase return (\EndOfPhaseReturn) after training on a task and its final return (\FinalReturn) across all tasks at the end of the stream.

Controlled comparisons across \BenchName{} indicate that method rankings depend jointly on shift type, task information, and evaluation design. First, the value of task information varies with what changes. Replay achieves the highest mean \FinalReturn on both the \DR{} and \DI{} Craftax streams across all three protocols, yet adding a phase identifier to boundary-aware training raises its mean final success rate from 0.32 to 0.43 on the \DR{} stream while lowering its mean normalized \FinalReturn from 0.89 to 0.84 on the \DI{} stream. Second, rankings depend on when and how policies are scored. Method pairs that maintain a consistent \EndOfPhaseReturn ordering across streams often reverse order on \FinalReturn when the final policy is evaluated on all tasks. 
On \TIL{} \MINATAR{}, EWC leads Replay when all nine visits receive equal weight. Averaging visits within each game and weighting all four games equally, including the single visit to Asterix, places Replay ahead.

Our contributions are:
\begin{itemize}
    \item \textbf{Diagnostic benchmark design.} We introduce \BenchName{}, which crosses four fixed task streams (\CR{}, \DR{}, \DI{}, and \MINATAR{}) with three task-information protocols (\TIL{}, \CIL{}, and \LL{}) to isolate how continual reinforcement learning methods respond to what changes and what information the agent receives.
    \item \textbf{Controlled evaluation framework.} We evaluate replay-based, parameter-based, and option- and skill-guided methods on a shared recurrent PQN backbone under matched schedules, comparing immediate \EndOfPhaseReturn against \FinalReturn across streams and regimes.
    \item \textbf{Empirical diagnostics.} The benchmark results indicate that method rankings do not transfer reliably across shift types, that task identifiers can improve \FinalReturn on one shift while degrading it on another, and that evaluation timing and revisit weighting can reverse conclusions drawn from a single summary score.
\end{itemize}

\section{Background and Related Work}
\label{sec:background}
\label{sec:related_work}

\paragraph{Task information in continual RL benchmarks.}
Existing continual RL benchmarks differ substantially in how they expose task identity and phase transitions to the agent (Table~\ref{tab:related_benchmarks}).
In supervised continual learning, whether task identity is available at evaluation separates standard incremental scenarios and strongly affects how multi-head architectures behave~\citep{vandeven2022three,farquhar2018towards,delange2022continual}.
Task identity can shape policy behavior even when it is omitted from the raw observation. In Continual World~\citep{wolczyk2021continual} and COOM~\citep{tomilin2023coom}, a task identifier selects a task-specific output head by default, while alternative variants supply the same identifier to a shared head as a one-hot input. Because both architectures condition actions on task identity, both remain \TIL{}. Holding the task stream and training boundaries fixed allows \BenchName{} to isolate task identity by comparing the same method under \TIL{} and \CIL{} protocols.

\begin{table}[htbp]
\centering
\caption{Comparison of \BenchName{} with related RL and continual-RL benchmarks across shift types, task-information regimes, method coverage, and scope.}
\label{tab:related_benchmarks}
\small
\setlength{\tabcolsep}{5pt}
\renewcommand{\arraystretch}{1.2}
\resizebox{\linewidth}{!}{%
\begin{tabular}{@{}
  L{0.15\linewidth}
  L{0.27\linewidth}
  L{0.20\linewidth}
  L{0.26\linewidth}
  L{0.22\linewidth}
@{}}
\toprule
\textbf{Benchmark} &
\textbf{Shift / task variation} &
\textbf{Task info.} &
\textbf{Method coverage} &
\textbf{Main scope} \\
\midrule

Continual World~\citep{wolczyk2021continual} &
Robotic manipulation task sequences &
Task-aware &
Continual-learning methods &
Continual robotic manipulation \\

\addlinespace[0.35em]

CORA~\citep{powers2022cora} &
RL game suite and procedural variation &
Task-aware; partial task-agnostic coverage &
Continual-learning methods &
Multi-domain continual RL \\

\addlinespace[0.35em]

COOM~\citep{tomilin2023coom} &
Game-based survival task sequences &
Task-aware &
RL baselines &
Continual survival games \\

\addlinespace[0.35em]

MinAtar~\citep{young2019minatar} &
Lightweight Atari-like games &
Single-task &
Standard RL baselines &
Efficient RL evaluation \\

\addlinespace[0.35em]

Craftax~\citep{matthews2024craftax} &
Procedural survival environments &
Single-task &
Standard RL baselines &
Procedural-generation RL \\

\addlinespace[0.35em]

MEAL~\citep{tomilin2025meal} &
Long multi-agent task sequences &
Multi-agent task-aware &
Multi-agent continual-learning methods &
Multi-agent continual RL \\

\addlinespace[0.35em]

Continual NavBench~\citep{kobanda2025continual} &
Navigation task variation &
Task-aware offline setting &
Offline RL adaptation methods &
Navigation-focused continual RL \\

\midrule

\textbf{\BenchName{}} &
\textbf{\CR{}; \DR{}; \DI{}; cross-game replacement} &
\textbf{\TIL{}; \CIL{}; \LL{}} &
\textbf{Standard RL baseline; continual-learning and temporal-abstraction methods} &
\textbf{Diagnostic CRL evaluation across shifts and information regimes} \\

\bottomrule
\end{tabular}%
}
\end{table}

Boundary signals serve a separate function by governing when the agent updates its training state rather than how the policy selects actions. When boundaries are announced, a switch signal tells EWC when to estimate parameter importance for the task just completed and triggers schedule resets. In CORA~\citep{powers2022cora}, this access is coupled to the choice of method: EWC relies on boundary announcements, whereas CLEAR~\citep{rolnick2019experience} replays experience without them. Under the \LL{} protocol in \BenchName{}, boundaries are withheld across all applicable methods, and EWC runs on a fixed update schedule. Removing boundary announcements therefore alters consolidation timing alongside exploration and learning-rate schedules. 
Removing boundary announcements aligns continual RL with task-free continual learning, where consolidation cannot wait for an explicit switch signal~\citep{aljundi2019taskfree}.

\paragraph{Preserving past behavior and learning new tasks.}

Replay-based methods mitigate forgetting by mixing stored transitions into ongoing updates~\citep{isele2018selective,rolnick2019experience}, yet this mechanism can conflict with new objectives when task identity is unavailable~\citep{kessler2022same}.
In the opening survival example, replacing wood gathering with drinking water reverses the optimal action at the same fork in the path. Our adaptation of Dark Experience Replay~\citep{buzzega2020dark} trains the network to reproduce stored Q-values. When the agent cannot distinguish the earlier task from the current one, matching past Q-values directly opposes learning the revised objective.

Parameter-based methods intervene directly on network weights to balance stability against plasticity~\citep{mesbahi2025position}. 
For stability, regularization methods such as EWC~\citep{kirkpatrick2017overcoming} and synaptic intelligence~\citep{zenke2017continual} penalize updates to weights estimated to be important for earlier tasks, while multi-timescale and dual-system approaches operate across different timescales to balance fast adaptation and slow consolidation~\citep{schwarz2018progress,kaplanis2018continual,anand2023prediction}.
Architectural approaches instead isolate parameters across tasks, either by expanding networks~\citep{rusu2016progressive} or by allocating fixed-capacity subnetworks as in PackNet~\citep{mallya2018packnet} and SupSup~\citep{wortsman2020supermasks}.
These approaches typically rely on phase identifiers at inference time and are thus primarily suited to the \TIL{} regime.
For plasticity, deep RL agents exhibit effective rank collapse~\citep{kumar2021implicit}, capacity loss~\citep{lyle2022understanding}, primacy bias~\citep{nikishin2022primacy}, and dormant neurons~\citep{sokar2023dormant}, alongside a declining ability to learn under non-stationarity~\citep{lyle2023understanding,abbas2023loss}. Continual Backprop~\citep{dohare2024loss} mitigates plasticity loss by replacing low-utility units, and our CB baseline adapts this mechanism through periodic random replacement of encoder units.

\paragraph{Option- and skill-guided exploration.}
Temporal abstraction addresses a complementary challenge in continual RL by allowing an agent to reuse exploratory behaviors across shifts before a new reward is observed, such as navigating to a river prior to receiving rewards for drinking. 
Formally, an option specifies an initiation condition, an internal policy, and a termination condition~\citep{sutton1999between}, and deep neural architectures have scaled option learning and reward-shift transfer to high-dimensional domains~\citep{bacon2017option,barreto2017successor}. Unsupervised discovery methods derive reusable behaviors without extrinsic rewards from distinct structural signals: spectral methods build on eigenoptions derived from the graph Laplacian~\citep{machado2017laplacian,klissarov2023deep}, whereas mutual-information and metric-aware methods train diverse, distinguishable skills~\citep{gregor2017variational,eysenbach2018diversity,sharma2020dynamics,park2024metra}.
In \BenchName{}, skills learned by DIAYN and METRA are executed as options under the same interface as DCEO. Because all three methods use options solely to guide exploration during training while evaluating only the main policy, \BenchName{} isolates whether temporally extended exploration improves adaptation and retention across shifts.

\section{Task Streams and Information Regimes}
\label{sec:streams}

\begin{figure}[t]
\centering
\newcommand{\floorpanel}[2]{%
  \begin{minipage}[t]{.239\linewidth}
    \centering
    \includegraphics[width=\linewidth]{figures/panels/floor#1.png}\\[-1pt]
    {\small #2}
  \end{minipage}}
\floorpanel{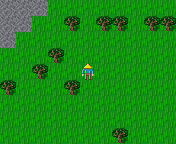}{Overworld}\hfill
\floorpanel{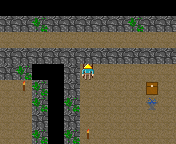}{Dungeon}\hfill
\floorpanel{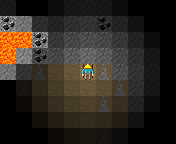}{Gnomish Mines}\hfill
\floorpanel{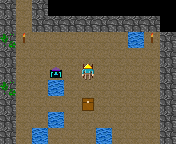}{Sewers}\par\smallskip
\floorpanel{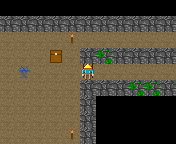}{Vaults}\hfill
\floorpanel{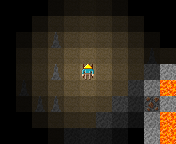}{Troll Mines}\hfill
\floorpanel{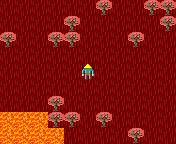}{Fire}\hfill
\floorpanel{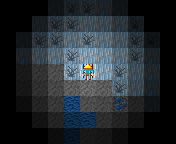}{Ice}
\caption{\textbf{Craftax environment shifts.} Starting views in one world, in phase order. Terrain, resources and visibility vary. Rewards stay fixed. The agent receives symbolic observations.}
\label{fig:es_floors}
\end{figure}

\begin{figure}[t]
\centering
\newcommand{\gamepanel}[2]{%
  \begin{minipage}[t]{.225\linewidth}
    \centering
    \includegraphics[width=\linewidth]{figures/panels/game#1.png}\\[-1pt]
    {\small #2}
  \end{minipage}}
\gamepanel{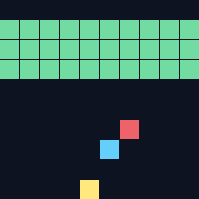}{Breakout}\hfill
\gamepanel{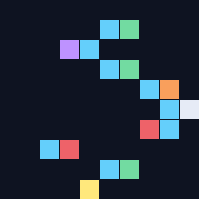}{Freeway}\hfill
\gamepanel{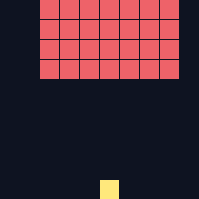}{Space Invaders}\hfill
\gamepanel{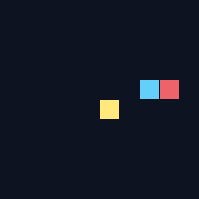}{Asterix}
\caption{\textbf{MinAtar game changes.} Games in order of first appearance. Colors show active channels in $10\times10$ observations after 4, 16, 8 and 16 no-op actions, respectively.}
\label{fig:minatar_games}
\end{figure}

\BenchName{} structures continual RL evaluation along two axes, pairing four fixed task streams (Table~\ref{tab:task_specification}) with three task-information regimes that govern what the agent observes at phase switches. Each stream follows a fixed phase order, holding the task sequence constant across regimes. Figures~\ref{fig:es_floors} and~\ref{fig:minatar_games} contrast the \DI{} stream within a single world against cross-game switches in \MINATAR{} that replace the entire task structure.

\paragraph{Task streams.}
These three Craftax variants reuse the environment core of Craftax-Symbolic-v1~\citep{matthews2024craftax}, but with modifications to the reward function configuration and the agent's starting location, isolating reward and environment shifts within a single observation and action interface. At each step, the agent receives a flat symbolic vector encoding its local view and player state, with up to three melee, two ranged, and three passive mobs permitted per floor during training and evaluation. Each Craftax phase uses a nominal budget of 20M frames, and Appendix~\ref{app:hyper} lists the exact phase sequences.

The \CR{} and \DR{} streams both begin in the Overworld (the first, easiest floor) but impose contrasting retention pressures through distinct achievement sequences. In the \CR{} stream, each of the 12 phases adds one achievement, progressing from Collect Wood through Place Furnace while keeping all earlier objectives active. In the \DR{} stream, only one achievement yields reward in each of the 12 phases. A target mask determines which achievements earn rewards and when completing a goal ends an episode. Because the agent observes available resources and episode endings, unlocking an achievement without terminating the episode rules it out as the current single target even without a phase identifier.

The \DI{} stream holds the original Craftax reward function fixed while advancing the starting location across eight floors in order of increasing difficulty, from the Overworld to Ice (the eighth, most difficult floor). Because the agent can still travel between floors, this stream isolates progressive shifts in initial terrain, resource distribution, visibility, and enemies without altering the reward specification.

The \MINATAR{}~\citep{young2019minatar} stream tests cross-game replacement with repeated visits across four games: Breakout (1), Freeway (2), Space Invaders (3), and Asterix (4). Using these indices, the nine phases follow the sequence 1-2-1-2-3-1-2-3-4, with a nominal budget of 15M frames per seed per phase. This expanding schedule probes retention and recovery across increasing delays, separating Task~1 (Breakout) from its second visit by one intervening phase, from its third visit by two intervening phases, and from final evaluation after phase~9 by three intervening phases. To evaluate all four games through a single network, observations are zero-padded to $10\times10\times8$ and game-specific valid actions are mapped onto a shared five-action interface in which the network receives the previous action and outputs five Q-values. Across all regimes, a game-specific mask restricts random action selection, greedy action selection, and the bootstrap maximum to valid actions without exposing the mask as a network input. Although the number of valid actions separates Space Invaders and Asterix from the remaining games, Breakout and Freeway share the same three active slots while assigning different movement axes to them (Table~\ref{tab:minatar_action_slots}), creating direct action-semantic interference whenever task identity is withheld.

\begin{table}[htbp]
\centering
\caption{The four fixed training streams. Craftax uses the same local observation and action interface throughout. A reward target can end a Craftax episode in addition to its ordinary termination conditions.}
\label{tab:task_specification}
\small
\begin{tabularx}{\linewidth}{@{}P{.20\linewidth}cYY@{}}
\toprule
Stream & Phases & Change at a phase switch & Reward and episode ending \\
\midrule
Craftax \CR{} & 12 & Add an achievement to the active set. & Reward each new active achievement. Reaching the full set ends the episode. \\
Craftax \DR{} & 12 & Replace the single target using a different achievement sequence. & Reaching the target gives one reward and ends the episode. \\
Craftax \DI{} & 8 & Change the starting floor, terrain, resources and enemies. & Original Craftax reward and ending rules. Travel between floors remains available. \\
MinAtar & 9 & Switch among four games with repeated visits. & Game-specific rewards, action effects and episode endings. \\
\bottomrule
\end{tabularx}
\end{table}

\begin{samepage}
\paragraph{Task-information regimes.}
While all agents observe episode endings, the three regimes differ in what signal the agent receives when training moves to a new phase. In the \TIL{} regime, the agent receives both a boundary signal and a phase identifier, which the policy can use at evaluation as an input or to select a head or mask. In the \CIL{} regime, the agent receives training boundaries while phase identifiers are withheld in both training and evaluation. Both boundary-aware regimes restart the linear exploration and learning-rate schedules, reinitialize the main optimizer, and reset the environment and recurrent state at the start of each phase. In the \LL{} regime, both boundaries and identifiers are withheld, the exploration rate remains fixed at $\epsilon=0.01$, and the learning rate stays constant across switches (Table~\ref{tab:hyperparams}). Comparing \TIL{} against \CIL{} therefore isolates task identity under matched schedules, whereas comparisons against \LL{} capture the joint effect of removing boundaries and switching to continuous training schedules.
\par\end{samepage}

\section{Learning Methods and Evaluation Protocol}
\label{sec:method}

\paragraph{Backbone and continual learning methods.}
All methods share a recurrent value-based backbone combining deep Q-learning~\citep{mnih2015human} with recurrent state tracking~\citep{hausknecht2015deep} through PQN~\citep{pqn}, isolating algorithmic mechanisms from architectural variation. The network concatenates the encoded observation with the previous action, appends a one-hot phase identifier in the \TIL{} regime, and passes this input through an LSTM to an action-value head. On this shared backbone, we evaluate continual learning methods spanning parameter regularization, subnetwork isolation, unit replacement, and experience replay. \textbf{EWC}~\citep{kirkpatrick2017overcoming} penalizes parameter changes weighted by a squared Q-gradient importance estimate (Appendix~\ref{app:hyper}), collecting one additional greedy rollout after each phase when training boundaries are announced and estimating importance from the current rollout every 1,024 lifetime updates in the \LL{} regime (Appendix~\ref{app:ewc_clock}). \textbf{CB}~\citep{dohare2024loss} addresses plasticity loss by periodically replacing randomly selected encoder units. \textbf{PackNet}~\citep{mallya2018packnet} and \textbf{SupSup}~\citep{wortsman2020supermasks} rely on phase identifiers to route parameters and are therefore evaluated only in the \TIL{} regime. PackNet freezes the unclaimed kernel weights with the largest absolute values after each phase, whereas SupSup learns base weights in phase~1 and fits phase-specific kernel masks over that frozen base. \textbf{Replay} adapts Dark Experience Replay~\citep{buzzega2020dark} with reservoir replacement, uniformly sampling 64 stored observations alongside their recurrent states and adding the mean squared error between current and stored Q-values over valid actions to the main loss with unit weight.

\paragraph{Option- and skill-guided exploration.}
To evaluate whether temporally extended exploration improves continual adaptation, DCEO~\citep{klissarov2023deep}, DIAYN~\citep{eysenbach2018diversity}, and METRA~\citep{park2024metra} each train a bank of eight auxiliary policies with intrinsic rewards under a shared execution interface. DCEO learns a five-dimensional Laplacian representation and rewards signed changes along its four nontrivial coordinates. DIAYN trains a discriminator on the next observation and rewards the log posterior of the selected skill minus its log prior. METRA learns an embedding subject to a one-step displacement constraint and rewards the projection of that displacement onto the centered skill vector.

During training, whenever no option is active in a parallel environment, the agent initiates a uniformly sampled option with probability $\epsilon$ and otherwise follows the greedy main policy. An active option selects its own greedy valid action and terminates at episode end, after eight steps, or with probability 0.2 per step. The main PQN learns from environment rewards collected along these trajectories, while only the main policy acts at evaluation.

\paragraph{Metrics.}
For a stream of $K$ phases, let $R_{j,i}$ denote the greedy evaluation return on task $i$ after training on phase $j$ (episode horizon and completion details appear in Appendix~\ref{app:benchmark_governance}). To place tasks on a comparable scale, we construct a \TIL{} reset reference that trains a fresh PQN in each phase and let $d_i$ denote its five-seed mean diagonal return on phase $i$. On \MINATAR{}, $d_i$ is averaged across repeated visits to the same game so that every visit uses a common denominator while retaining equal weight in the stream average (for example, Breakout phases 1, 3, and 6 share one reference value and each carries weight $1/9$). Main results use the score
\begin{equation}
 S_{j,i}=\begin{cases}
 R_{j,i} & \text{on the \DR{} stream},\\
 R_{j,i}/d_i & \text{on the other three streams}.
 \end{cases}
\end{equation}
On the \DR{} stream, $R_{j,i}$ is the fraction of completed episodes that reach the target. Because the reset reference achieves zero phase-end success on five of the twelve targets, reporting raw success rates keeps all targets on a common scale. Appendix~\ref{app:benchmark_governance} defines the reference-normalized scores used in supplementary diagnostics.

Our two primary metrics summarize immediate task acquisition and end-of-stream retention as
\begin{equation}
\EndOfPhaseReturnM
=
\frac{1}{K}\sum_{t=1}^{K} S_{t,t},
\quad\text{and}\quad
\FinalReturnM
=
\frac{1}{K}\sum_{t=1}^{K} S_{K,t}.
\end{equation}
Here \EndOfPhaseReturn averages the diagonal of the score matrix, whereas \FinalReturn averages its last row, giving equal weight to each phase, including repeated visits in \MINATAR{}. Both metrics are calculated within each seed and then summarized across the five seeds, directly contrasting what a method acquires immediately after training against what its final policy retains.

\providecommand{\ShiftTrainingTable}{Table~12}
\providecommand{\ShiftHeadTable}{Table~13}
\providecommand{\ShiftScheduleTable}{Table~18}

\section{Experiments and Analysis}
\label{sec:experiments}

\subsection{Experimental Setup and Score Decomposition}
\label{sec:exp_setup}

Across the four task streams, we evaluate nine methods in the \TIL{} regime and seven methods in each of the \CIL{} and \LL{} regimes. Combining these 92 main configurations with four reset references, four multi-head variants, two additional DCEO option counts, and four hybrids yields 106 configurations, each run across five independent seeds (0--4). Nominal budgets of 20M frames per Craftax phase and 15M frames per \MINATAR{} phase are rounded up to complete rollout updates, and wall-clock measurements include evaluation and auxiliary updates (Table~\ref{tab:codex_compute}).

A policy can score well on an early task even when it acquires the required behavior only during the final phase. Reset references measure what the final phase alone can teach, whereas comparing \EndOfPhaseReturn against \FinalReturn tracks how an agent's performance changes after each task's own training phase. Online behavior policies are tracked via frame-weighted training return on the original reward scales (\ShiftTrainingTable{}). Table~\ref{tab:main_grid} reports greedy success rates on the \DR{} stream and reset-normalized greedy returns elsewhere, with sample standard deviations (SDs) given in Tables~\ref{tab:metric_FR} and~\ref{tab:metric_EOR}. For method $m$, we decompose the gap between final and phase-end performance as
\[
D_m = \FinalReturnM_m - \EndOfPhaseReturnM_m
    = \frac{1}{K}\sum_{i=1}^{K-1}
       \bigl(S^{m}_{K,i}-S^{m}_{i,i}\bigr),
\]
where the final phase ($i=K$) cancels and each remaining term measures the net change on an earlier task between its own phase end and final evaluation, including any gains during revisits. For any two methods $A$ and $B$, the final gap equals the phase-end gap plus $D_A - D_B$, where a positive $D_A - D_B$ indicates that $A$ lost less, gained more, or both across earlier tasks. Unless stated otherwise, numerical contrasts below are computed from the displayed means.

\begin{table}[htbp]
\centering
\caption{Five-seed mean FR with EoP in parentheses. The disjoint-reward stream uses raw success rates. The other streams use reset-normalized scores. Bold marks the highest \FinalReturn in each row, including ties to two decimals. Dashes denote methods that require task identifiers.}
\label{tab:main_grid}
\small
\setlength{\tabcolsep}{4pt}
\renewcommand{\arraystretch}{1.18}
\resizebox{\linewidth}{!}{%
\begin{tabular}{llccccccccc}
\toprule
Stream & Regime
& PQN & EWC & CB & PackNet & SupSup & Replay & DCEO & DIAYN & METRA \\
\midrule
\multirow{3}{*}{\MINATAR{}}
& \TIL{} & 0.12 (0.99) & \textbf{0.35} (0.47) & 0.02 (0.71) & 0.02 (0.17) & \textbf{0.35} (0.35) & 0.17 (0.95) & 0.11 (0.93) & 0.11 (0.95) & 0.11 (0.90) \\
& \CIL{} & 0.12 (0.99) & \textbf{0.30} (0.49) & 0.01 (0.71) & -- & -- & 0.21 (0.95) & 0.11 (0.90) & 0.11 (0.93) & 0.11 (0.93) \\
& \LL{}  & 0.10 (0.96) & 0.15 (0.23) & 0.06 (0.85) & -- & -- & \textbf{0.18} (0.95) & 0.11 (1.00) & 0.11 (1.00) & 0.11 (1.02) \\
\midrule
\multirow{3}{*}{\CR{}}
& \TIL{} & 1.06 (1.05) & 0.81 (0.84) & 0.43 (0.83) & 0.55 (0.55) & 0.10 (0.11) & 1.05 (1.04) & 1.06 (1.04) & 0.98 (0.80) & \textbf{1.07} (1.05) \\
& \CIL{} & \textbf{1.06} (1.04) & 0.80 (0.80) & 0.43 (0.86) & -- & -- & \textbf{1.06} (1.05) & 1.05 (1.01) & 0.65 (0.62) & \textbf{1.06} (1.04) \\
& \LL{}  & \textbf{1.05} (1.03) & 0.74 (0.73) & 0.48 (0.89) & -- & -- & \textbf{1.05} (1.03) & \textbf{1.05} (1.02) & 0.79 (0.69) & \textbf{1.05} (1.02) \\
\midrule
\multirow{3}{*}{\DR{}}
& \TIL{} & 0.04 (0.55) & 0.13 (0.48) & 0.00 (0.50) & 0.02 (0.19) & 0.19 (0.19) & \textbf{0.43} (0.74) & 0.04 (0.50) & 0.00 (0.17) & 0.22 (0.61) \\
& \CIL{} & 0.05 (0.56) & 0.06 (0.49) & 0.02 (0.52) & -- & -- & \textbf{0.32} (0.75) & 0.17 (0.53) & 0.00 (0.22) & 0.20 (0.60) \\
& \LL{}  & 0.05 (0.52) & 0.04 (0.42) & 0.00 (0.49) & -- & -- & \textbf{0.19} (0.68) & 0.04 (0.47) & 0.00 (0.23) & 0.10 (0.52) \\
\midrule
\multirow{3}{*}{\DI{}}
& \TIL{} & 0.72 (1.14) & 0.69 (0.98) & 0.36 (0.90) & 0.37 (0.54) & 0.45 (0.45) & \textbf{0.84} (1.18) & 0.58 (1.08) & 0.60 (0.82) & 0.72 (1.10) \\
& \CIL{} & 0.68 (1.14) & 0.74 (0.96) & 0.41 (0.91) & -- & -- & \textbf{0.89} (1.20) & 0.71 (1.08) & 0.51 (0.76) & 0.74 (1.10) \\
& \LL{}  & 0.68 (1.19) & 0.64 (0.90) & 0.41 (1.02) & -- & -- & \textbf{0.90} (1.23) & 0.74 (1.07) & 0.67 (0.94) & 0.59 (1.05) \\
\bottomrule
\end{tabular}%
}
\end{table}

\subsection{The Value of Earlier Experience Across Shifts}
\label{sec:exp_shift_conditioned}

\paragraph{Earlier tasks remain reachable under cumulative rewards.}
Reward changes alone do not guarantee that final performance depends on earlier phases. On the \CR{} stream, a reset baseline trained from scratch in each phase reaches 0.99 \FinalReturn, close to the 1.06 achieved by \TIL{} PQN trained across all phases; on the \DI{} stream, the corresponding scores drop to 0.26 and 0.72 (Table~\ref{tab:pqn_task_info_ablation}). Because the reset policy averages 1.00 on the final phase by construction, removing the last task yields $(K\,\FinalReturnM_{\mathrm{reset}}-1)/(K-1)$, or approximately 0.99 on earlier \CR{} tasks compared with 0.15 on earlier \DI{} floors. On the \CR{} stream, the final phase still rewards every earlier achievement, whereas on the \DI{} stream every final-phase episode starts on Ice even though the reward rule stays fixed and floor travel remains possible. Training on the final phase alone therefore suffices for high earlier-task scores on the stream whose reward changes, but not on the stream whose starting environment shifts. 

\paragraph{Replay across cumulative-reward and environment-shift streams.}
Replay's advantage tracks whether earlier tasks remain accessible during late-phase training, because replay continues updating predictions on stored inputs even when the current policy stops visiting them. On the \CR{} stream, where final-phase training already yields high earlier-task scores, Replay and PQN finish within 0.01 \FinalReturn under every protocol. On the \DI{} stream, Replay leads PQN on \EndOfPhaseReturn across all three protocols and widens that lead by final evaluation, for instance from 0.06 to 0.21 under \CIL{} training and from 0.04 to 0.22 under \LL{} training (Table~\ref{tab:main_grid}). Across the main grid, Replay attains the highest mean \EndOfPhaseReturn and \FinalReturn under all three protocols on both the \DI{} and \DR{} streams.

\paragraph{Behavior reuse after reward replacement.}
On the \DR{} stream, Replay improves immediate task acquisition rather than solely preventing post-phase forgetting. Collecting wood remains necessary for crafting a wooden pickaxe even after wood collection ceases to yield reward or terminate episodes, so the action stays useful while its expected return changes. Although Replay trains the network to reproduce stored Q-values from earlier phases, it leads PQN on \EndOfPhaseReturn without task identifiers under both \CIL{} (0.75 versus 0.56) and \LL{} (0.68 versus 0.52) training. Retention after each target's phase cannot explain an advantage already present at phase end, and under \LL{} training the lead narrows to 0.14 by final evaluation. On \MINATAR{}, the pattern reverses under every protocol, with Replay trailing PQN on \EndOfPhaseReturn while finishing ahead on \FinalReturn.

\paragraph{Cross-stream rank reversals.}
Method rankings reverse frequently across shift types, and most boundary-aware reversals persist under single-seed perturbations (Table~\ref{tab:rank_consistency}). Within each metric and protocol, we compare all eligible pairs using unrounded five-seed means, ignoring ties and counting a pair once if each method leads on at least one stream. Under \TIL{} training, 20 of 36 pairs reverse across streams on \FinalReturn and 15 reverse on \EndOfPhaseReturn. Because deep RL rankings can be sensitive to random seeds and evaluation choices~\citep{henderson2018deep, agarwal2021deep,patterson2024empirical}, we conduct a leave-one-seed-out sensitivity analysis by independently omitting one complete run from each method and evaluating all 25 pairwise combinations of four-seed subsets on each stream. This criterion preserves 19 of 20 \FinalReturn reversals under \TIL{} training and 7 of 8 under \CIL{} training, whereas fewer reversals persist under the continuous \LL{} protocol (Table~\ref{tab:rank_consistency}).

\begin{table}[htbp]
\centering
\caption{Method pairs whose ordering changes. The EoP and FR columns count reversals across streams. The last four columns count reversals between metrics within each stream. Counts use unrounded five-seed means. Parentheses show how many reversals persist under the seed omission check in Section~\ref{sec:exp_shift_conditioned}. CR, DR and ES denote cumulative rewards, disjoint rewards and environment shifts.}
\label{tab:rank_consistency}
\small
\setlength{\tabcolsep}{5pt}
\begin{tabular}{@{}lrccrrrr@{}}
\toprule
& & \multicolumn{2}{c}{Across streams} & \multicolumn{4}{c}{Between EoP and FR} \\
\cmidrule(lr){3-4}\cmidrule(l){5-8}
Regime & Pairs & EoP & FR & CR & DR & ES & MinAtar \\
\midrule
\TIL{} & 36 & 15 (8) & 20 (19) & 5 (1) & 10 (6) & 6 (3) & 18 (13) \\
\CIL{} & 21 & 6 (6) & 8 (7) & 2 (2) & 3 (1) & 6 (1) & 9 (7) \\
\LL{}  & 21 & 11 (9) & 11 (5) & 5 (2) & 4 (1) & 5 (1) & 11 (8) \\
\bottomrule
\end{tabular}
\end{table}

Eight \TIL{} pairs illustrate how uniform phase-end rankings can invert across shifts at final evaluation. Each of PQN, Replay, DCEO, and METRA outperforms both EWC and SupSup on \EndOfPhaseReturn across all four streams. At final evaluation, all eight leads persist on the \CR{} stream while all eight reverse on \MINATAR{}, confirming that phase-end acquisition orderings do not predict final retention orderings across distinct shifts.

\subsection{Acquisition and Performance After Further Training}
\label{sec:exp_metrics}

\paragraph{Smaller post-phase declines do not guarantee higher final returns.}
EWC earns lower online training returns and lower \EndOfPhaseReturn than PQN across all twelve stream-protocol combinations (\ShiftTrainingTable{} and Table~\ref{tab:main_grid}), finishing behind PQN on the \CR{} stream and ahead on \MINATAR{} under every protocol. On the \DI{} stream, EWC incurs a smaller post-phase drop than PQN in all three regimes, yet finishes ahead only under \CIL{} training, where a 0.24 advantage in $D_m$ offsets a 0.18 deficit on \EndOfPhaseReturn. Under \LL{} training, a comparable 0.25 advantage in $D_m$ leaves EWC behind because its initial \EndOfPhaseReturn deficit reaches 0.29.

On \MINATAR{}, EWC and SupSup drive most within-stream reversals between \EndOfPhaseReturn and \FinalReturn. Under \TIL{} training, both finish at 0.35 \FinalReturn from \EndOfPhaseReturn means of 0.47 and 0.35, overtaking CB and DIAYN alongside the four methods identified above. EWC and SupSup account for 12 of the 18 within-stream reversals in Table~\ref{tab:rank_consistency}, reflecting a trade-off between acquisition and retention that we decompose by game in Section~\ref{sec:exp_individual}.

\paragraph{Timing of encoder replacement in CB.}
CB's sharp drop in \FinalReturn on the \CR{} stream aligns with its periodic unit-replacement cycle rather than sensitivity to task identifiers. Under \TIL{} training, CB nearly matches PQN in online return (5.67 versus 5.72) and matches EWC on \EndOfPhaseReturn (0.83 versus 0.84), yet falls well behind EWC on \FinalReturn (0.43 versus 0.81). Withholding identifiers leaves nearly the same final gap (0.43 versus 0.80), ruling out conditioning on disused labels as the explanation.

Under the \CR{} frame budget (\ShiftScheduleTable{}), training spans $U=240{,}058{,}368/(256\times32)=29{,}304$ rollout updates. Following the schedule in Appendix~\ref{app:hyper}, CB begins replacing encoder units at $\lfloor0.10U\rfloor=2{,}930$ updates and repeats every $\lfloor0.05U\rfloor=1{,}465$ updates. Phase~11 ends 492 updates after a replacement draw, whereas phase~12 ends only four updates after the draw at update 29,300. Because every term in \FinalReturn evaluates the same final network at this single point in the cycle, a transient disruption immediately following replacement can depress all of \FinalReturn while affecting only a subset of the checkpoints entering \EndOfPhaseReturn.

\subsection{Task Information During Learning and Evaluation}
\label{sec:exp_info_withdrawal}

\paragraph{Reaching hidden targets without identifying them.}
Without phase identifiers, a fixed policy can succeed on multiple \DR{} targets without distinguishing them in advance. When the same policy is evaluated on Make Wood Pickaxe and Make Wood Sword from identical initial states and environmental randomness, the interaction histories coincide until either target is reached. Continuing past wood collection rules out Collect Wood while leaving both crafting targets consistent with the observed history, so a policy that executes achievements sequentially can satisfy several hidden targets along the same path.

During training, terminal rewards can still shape subsequent episodes while the active target remains fixed, and each phase-end checkpoint uses weights adapted to that phase's target. At final evaluation, recurrent state is reset for each task and a single set of weights is tested across all twelve targets. Without identifiers, that policy must act on histories compatible with multiple goals, whereas a familiar identifier can disambiguate them before the first action, even though a newly introduced one-hot identifier still leaves the agent to discover which achievement yields reward.

\paragraph{Shift-dependent value of task identifiers.}
Adding phase identifiers under matched boundary schedules (moving from \CIL{} to \TIL{}, Section~\ref{sec:streams}) alters retention differently depending on what the identifier indexes. On the \DR{} stream, the identifier specifies the active achievement; on the \DI{} stream, it records the starting floor even after the agent moves to another floor, allowing different identifiers to accompany decisions on the same floor under a shared reward rule. Subtracting PQN's score in each condition from Replay and EWC isolates this interaction across methods (Table~\ref{tab:main_grid}):
\begin{center}
\small
\setlength{\tabcolsep}{4pt}
\begin{tabular}{@{}llrrrr@{}}
\toprule
& & \multicolumn{2}{c}{Phase-end gap} & \multicolumn{2}{c}{Final gap} \\
\cmidrule(lr){3-4}\cmidrule(l){5-6}
Stream & Method & Without ID & With ID & Without ID & With ID \\
\midrule
\DR{} & Replay & $+0.19$ & $+0.19$ & $+0.27$ & $+0.39$ \\
      & EWC    & $-0.07$ & $-0.07$ & $+0.01$ & $+0.09$ \\
\DI{} & Replay & $+0.06$ & $+0.04$ & $+0.21$ & $+0.12$ \\
      & EWC    & $-0.18$ & $-0.16$ & $+0.06$ & $-0.03$ \\
\bottomrule
\end{tabular}
\end{center}
Across both streams, \EndOfPhaseReturn gaps move by at most 0.02. At final evaluation, both Replay and EWC gain relative to PQN when the identifier labels the reward target, and both lose 0.09 relative to PQN when it labels the starting floor. The shared pattern across replay-based and regularization-based methods indicates that the value of task identifiers depends on shift semantics rather than a single retention mechanism.

\paragraph{Lower bound on identifier gains across earlier targets.}
On the \DR{} stream, Replay's identifier gain reflects improvements on earlier targets rather than the final phase alone. Adding the identifier leaves Replay's training return at 0.69 and shifts its \EndOfPhaseReturn from 0.75 to 0.74, while raising \FinalReturn from $0.32\pm0.01$ to $0.43\pm0.07$. Even allowing for rounding, the increase is at least 0.10, which exceeds the $1/12$ maximum contribution of any single target and implies gains on at least two targets. Even if success on the twelfth target rose from zero to one, mean success across the first eleven targets would increase by at least $(12\times0.10-1)/11$, or roughly 1.8 percentage points. By contrast, EWC's increase from 0.06 to 0.13 remains small enough to be explained by a single target.

For PQN, a minimal aggregate shift in \FinalReturn (0.05 to 0.04) conceals opposing target-level changes (Table~\ref{tab:dr_target_success}). Adding the identifier lowers \EndOfPhaseReturn on Place Table from 78.7\% to 62.0\% while raising \FinalReturn from 0.2\% to 6.2\%; on Wake Up, both regimes achieve 100\% \EndOfPhaseReturn, yet \FinalReturn drops from 23.4\% to 4.0\% with the identifier. Because the \TIL{} protocol supplies the identifier during both training and evaluation, even matched phase-end scores cannot separate its role in reducing interference during later training from its role in selecting behaviors at evaluation.

\paragraph{Effects of continuous \LL{} training.}
Removing training boundaries under the \LL{} protocol simultaneously holds exploration at $\epsilon=0.01$, omits optimizer resets, and carries state across switches (\ShiftScheduleTable{}). Because fixed exploration lowers exploratory noise, every shared method except EWC earns higher online training returns under \LL{} on \MINATAR{}, the \CR{} stream, and the \DI{} stream (\ShiftTrainingTable{}), even when greedy performance does not improve. On \MINATAR{}, for example, Replay's online return rises from 40.51 to 58.99 while its greedy \EndOfPhaseReturn stays at 0.95 and its \FinalReturn falls from 0.21 to 0.18. On the \DR{} stream, by contrast, only DIAYN increases online return and the remaining six methods also decline on greedy \EndOfPhaseReturn, indicating that continuous training degrades the learned policies themselves when rewards are replaced. EWC declines on online return, \EndOfPhaseReturn, and \FinalReturn on every stream (dropping from 0.49 to 0.23 \EndOfPhaseReturn and from 0.30 to 0.15 \FinalReturn on \MINATAR{}). Without boundaries, its periodic update rule (Appendix~\ref{app:ewc_clock}) begins accumulating importance from the current rollout during the first phase with unit decay (\ShiftScheduleTable{}), penalizing parameter updates before any earlier task exists to protect.

\subsection{Evidence from Individual Targets and Game Visits}
\label{sec:exp_individual}

\paragraph{Consistent acquisition of difficult targets across Replay runs.}
Replay's \DR{} advantage over PQN reflects consistent acquisition of difficult targets in every seed rather than isolated outlier runs. Under \TIL{} training, PQN finishes at 0\% on both Place Plant and Eat Plant despite reaching 100\% \EndOfPhaseReturn on Place Plant and 0\% on Eat Plant (Table~\ref{tab:dr_target_success}). Eat Plant belongs to five targets, alongside Collect Stone, Collect Coal, Make Wood Pickaxe, and Make Wood Sword, on which PQN averages at most 1.1\% \EndOfPhaseReturn under either boundary-aware protocol.

Seed-level summary statistics bound Replay's performance on these five targets in every run. Replay achieves \EndOfPhaseReturn of $0.74\pm0.00$ with identifiers and $0.75\pm0.00$ without them (Table~\ref{tab:metric_EOR}). For five seed scores $x_j$ with sample standard deviation $s$, $\sum_j(x_j-\bar{x})^2=4s^2$ implies $x_j\geq\bar{x}-2s$; accounting for two-decimal rounding gives $x_j\geq0.735-2(0.005)=0.725$ in the \TIL{} regime and $x_j\geq0.735$ in the \CIL{} regime. Let $b_j$ denote the second-highest phase-end success rate among the five difficult targets in run $j$. Even if Replay solves the seven remaining targets and the best of the five perfectly, the other four each contribute at most $b_j$, giving
\[
12x_j \leq 8+4b_j
\quad\Longrightarrow\quad
b_j \geq (12x_j-8)/4.
\]
Every Replay run therefore reaches at least 17.5\% \EndOfPhaseReturn on two or more of these five targets with identifiers and at least 20.5\% without them, although the specific targets can vary across runs. For PQN, nonnegativity bounds any single seed's success rate at five times the five-seed mean, giving an upper bound of $5\times1.15\%<6\%$ on each of the five targets even after rounding.

\paragraph{Retention versus subsequent acquisition on \MINATAR{}.}
On \TIL{} \MINATAR{}, EWC's \FinalReturn lead over Replay ($0.35\pm0.03$ versus $0.17\pm0.02$, reversing their \EndOfPhaseReturn ordering of $0.47\pm0.03$ versus $0.95\pm0.02$) reflects a trade-off between preserving Breakout and learning subsequent games (Table~\ref{tab:visit_scores}). Both methods finish their final Breakout visit (B6) at comparable scores (0.99 for Replay versus 0.95 for EWC), yet finish final evaluation under that identifier at 0.07 and 0.93, respectively.

\begin{table}[htbp]
\centering
\caption{Task-aware MinAtar by visit. For each visit, we evaluate the policy with the same phase identifier at the end of that visit and after phase 9. B, F, S and A denote Breakout, Freeway, Space Invaders and Asterix. Entries are five-seed means relative to the game's reset reference. Values below 0.005 round to 0.00.}
\label{tab:visit_scores}
\small
\setlength{\tabcolsep}{4pt}
\begin{tabular*}{\linewidth}{@{\extracolsep{\fill}}llrrrrrrrrr@{}}
\toprule
Method & Evaluation & B1 & F2 & B3 & F4 & S5 & B6 & F7 & S8 & A9 \\
\midrule
Replay & Phase end & 0.87 & 0.88 & 0.96 & 0.95 & 0.95 & 0.99 & 0.94 & 0.99 & 1.00 \\
       & Final     & 0.04 & 0.00 & 0.08 & 0.00 & 0.14 & 0.07 & 0.00 & 0.21 & 1.00 \\
\midrule
EWC    & Phase end & 0.96 & 0.31 & 0.96 & 0.35 & 0.17 & 0.95 & 0.35 & 0.16 & 0.01 \\
       & Final     & 0.57 & 0.13 & 0.83 & 0.17 & 0.07 & 0.93 & 0.28 & 0.15 & 0.01 \\
\bottomrule
\end{tabular*}
\end{table}

Over the identical frame budget following B6 on Freeway, Space Invaders, and Asterix, Replay reaches phase-end scores of 0.94, 0.99, and 1.00, whereas EWC reaches 0.35, 0.16, and 0.01. EWC's retention lead on Breakout thus coincides with poor acquisition on every subsequent game under a fixed interaction budget. Although EWC loses less across all eight earlier visits, it still finishes behind Replay on both Space Invaders visits: from S8 to final evaluation, EWC slips from 0.16 to 0.15, whereas Replay drops from 0.99 to 0.21 and remains ahead.

\paragraph{Sensitivity to Asterix weighting and visit identifiers.}
Across the three recurring games alone, EWC's retention lead is invariant to which historical identifier is evaluated. Holding the phase-9 networks fixed and selecting one identifier per recurring game (even allowing different selections per method), the sum of EWC's lowest final means ($0.57+0.13+0.07=0.77$) exceeds the sum of Replay's highest ($0.08+0.00+0.21=0.29$). Phase-end scores reverse this inequality for every identifier choice, with EWC's highest sum ($0.96+0.35+0.17=1.48$) falling below Replay's lowest ($0.87+0.88+0.95=2.70$).

Including Asterix, which is evaluated immediately after training and contributes 1.00 for Replay against 0.01 for EWC, makes the aggregate ranking sensitive to both game weighting and identifier selection. Averaging final scores across visits within each game before weighting all four games equally raises Asterix's weight from $1/9$ to $1/4$ and places Replay ahead of EWC, overturning the equal-visit ranking. Even with game weights fixed at $1/4$, Replay leads under the earliest visit identifiers (B1, F2, S5, A9), whereas EWC leads under the latest (B6, F7, S8, A9). Choice of historical identifier therefore reverses the ranking only once final-phase acquisition of Asterix enters the score.

\paragraph{Aggregation sensitivity without identifiers.}
Under \LL{} \MINATAR{}, the summary statistic itself can invert rankings: Replay and EWC have close five-seed \FinalReturn means ($0.18\pm0.08$ versus $0.15\pm0.08$), whereas pooling normalized final scores across seeds and visits under the interquartile mean places EWC ahead (0.13 versus 0.04, Table~\ref{tab:iqm_FR}). Equal-visit averaging fixes each game's weight in advance, while method-specific trimming permits different games and seeds to populate the central quartiles.

\subsection{Output Sharing and Exploration}
\label{sec:exp_taskid_ablation}
\label{sec:exp_hybrid_methods}

\paragraph{Interaction between output routing and reward structure.}
Routing outputs to task-specific heads degrades retention when later phases reinforce earlier tasks, yet provides a modest gain when action semantics conflict across games (Table~\ref{tab:pqn_task_info_ablation}). On the \CR{} stream, shared and multi-head \TIL{} PQN both reach 1.05 \EndOfPhaseReturn (\ShiftHeadTable{}), yet finish at 1.06 and 0.11 \FinalReturn, whereas a reset baseline trained only on phase~12 scores 0.99. Later rewards thus suffice to train a policy that scores well on earlier tasks under a shared head, which continues receiving updates, whereas multi-head routing halts direct updates to earlier heads while the shared encoder features underneath them drift.

\begin{table}[htbp]
\centering
\caption{Final return of boundary-aware PQN configurations (five-seed mean). Both additional baselines use phase identifiers. Disjoint rewards use raw success rates. Bold marks the highest FR per stream.}
\label{tab:pqn_task_info_ablation}
\small
\setlength{\tabcolsep}{7pt}
\renewcommand{\arraystretch}{1.18}
\begin{tabular}{lcccc}
\toprule
Variant & \MINATAR{} & \CR{} & \DR{} & \DI{} \\
\midrule
\TIL{} & 0.12 & \textbf{1.06} & 0.04 & \textbf{0.72} \\
\CIL{} & 0.12 & \textbf{1.06} & \textbf{0.05} & 0.68 \\
\texttt{PQN\_MH} (\TIL{}) & \textbf{0.16} & 0.11 & 0.03 & 0.26 \\
\texttt{PQN\_reset} (\TIL{}) & 0.11 & 0.99 & 0.01 & 0.26 \\
\bottomrule
\end{tabular}
\end{table}

On \MINATAR{}, both architectures reuse output weights when a game recurs, and routing by game prevents Freeway updates from modifying the Breakout head directly even as both games update the shared encoder. Because Breakout and Freeway map different movement axes onto identical action slots, isolating output heads blocks conflicting action-value updates rather than beneficial reinforcement, raising \FinalReturn from $0.12\pm0.00$ to $0.16\pm0.06$.

\paragraph{Distinct failure modes behind similar final scores.}
Similar endpoint scores among subnetwork methods can conceal opposite failure modes. On the \CR{} stream, SupSup (which learns masks over a base frozen after phase~1) finishes at 0.10 \FinalReturn, close to multi-head PQN's 0.11, yet its \EndOfPhaseReturn is already 0.11, indicating acquisition failure rather than forgetting. PackNet, which reserves weights progressively, holds at 0.55 on both metrics. On the \DR{} stream, SupSup and PackNet tie at 0.19 \EndOfPhaseReturn before finishing at 0.19 and 0.02 \FinalReturn, reversing their ordering across two twelve-phase streams: the \CR{} gap arises at acquisition, whereas the \DR{} gap arises through subsequent forgetting.

\paragraph{Online exploration returns versus greedy phase-end evaluation.}
Option- and skill-guided methods earn less than PQN online on \MINATAR{} under every protocol (\ShiftTrainingTable{}), yet all three exceed PQN on greedy \EndOfPhaseReturn under \LL{} training; for example, DCEO earns 36.94 against PQN's 53.36 online while reaching 1.00 against 0.96 on \EndOfPhaseReturn. Because online returns reflect exploratory option actions on raw game scales whereas \EndOfPhaseReturn evaluates the greedy main policy on reset-normalized scales, the two criteria favor different methods under identical training budgets.

On the \TIL{} \DR{} stream, the intrinsic objective strongly affects greedy acquisition even under the same uniform selector over eight options. METRA exceeds DIAYN by $0.61-0.17=0.44$ on \EndOfPhaseReturn. Because even a full unit advantage across all five difficult targets in Section~\ref{sec:exp_individual} contributes at most $5/12$, and the observed gap exceeds this bound after accounting for rounding, METRA must also lead DIAYN on at least one of the seven remaining targets where PQN achieves 62.0\% to 100\% \EndOfPhaseReturn.

\paragraph{Option selection versus learned policy changes.}
Identifier-induced drops in DCEO arise primarily after phase end rather than from changes in option initiation. Conditional on initiation, DCEO samples uniformly with or without identifiers, yet adding the cue lowers \FinalReturn from 0.17 to 0.04 on the \DR{} stream and from 0.71 to 0.58 on the \DI{} stream, while \EndOfPhaseReturn shifts only from 0.53 to 0.50 on the \DR{} stream and remains at 1.08 on the \DI{} stream. Changing the number of options does alter sampling probabilities: with a five-dimensional representation on the \TIL{} \DR{} stream, two, four, and eight DCEO options yield \EndOfPhaseReturn means of 0.4639, 0.4299, and 0.4967 (Table~\ref{tab:number_options}), each doubling adding signed directions while halving each existing option's selection probability, yet none matches PQN's 0.5496.

\paragraph{Acquisition cost of adding exploration to different base methods.}
Adding the same exploration mechanism can yield opposite final outcomes depending on how much phase-end performance the base method gives up (Table~\ref{tab:p5_overview}). On the \TIL{} \DI{} stream, adding DIAYN lowers PQN's \FinalReturn from 0.72 to 0.60 while raising Replay's from 0.84 to 0.90. Comparing these shifts with adding DCEO to EWC on the same stream separates acquisition cost from post-phase change, subtracting each base method from its hybrid:
\begin{center}
\small
\begin{tabular}{@{}llrrr@{}}
\toprule
Base method & Added method & $\Delta\EndOfPhaseReturnM$ & $\Delta\FinalReturnM$ & $\Delta D$ \\
\midrule
PQN    & DIAYN & $-0.32$ & $-0.12$ & $+0.20$ \\
Replay & DIAYN & $-0.03$ & $+0.06$ & $+0.09$ \\
EWC    & DCEO  & $-0.03$ & $-0.03$ & $\phantom{+}0.00$ \\
\bottomrule
\end{tabular}
\end{center}
DIAYN yields a larger positive $\Delta D$ for PQN ($+0.20$) than for Replay ($+0.09$), even though PQN's \FinalReturn declines. The gap between the two responses is already 0.29 at phase end and narrows to 0.18 at final evaluation, indicating that Replay benefits primarily because it sacrifices only 0.03 in \EndOfPhaseReturn rather than 0.32. Because $\Delta D$ compares net changes from unequal starting scores, a larger $\Delta D$ leaves open which policy finishes higher on earlier floors.

Comparing the two hybrids on the \DI{} stream further indicates that equal phase-end costs can precede opposite final outcomes. Both DIAYN with Replay and DCEO with EWC trail their base methods by 0.03 on \EndOfPhaseReturn, yet DCEO with EWC retains that 0.03 deficit on \FinalReturn whereas DIAYN with Replay finishes 0.06 ahead. On \MINATAR{}, neither hybrid improves final retention over its base method: DIAYN with Replay matches Replay at 0.17 \FinalReturn, and DCEO with EWC finishes below EWC (0.30 versus 0.35). The net effect of temporally extended exploration therefore depends jointly on the stream, the base method's acquisition resilience, and its retention dynamics.

\section{Discussion and Limitations}
\label{sec:discussion}
\label{sec:conclusion}

\paragraph{Continuity of practice.}
In the \DR{} stream, later goals may require a skill that no longer earns a direct reward. In the \DI{} stream, the reward rule stays fixed while earlier floors cease to be starting points. Even when earlier achievements still pay, as in \CR{}, head routing determines whether later experience directly updates earlier output weights. Acquisition can draw on retained skills, and later practice can restore performance without an explicit revisit.

\paragraph{Scope of inference.}
\BenchName{} fixes task order across seeds, leaving sensitivity to alternative curricula untested. Reward persistence varies alongside target sets, order, and termination rules. Future work could vary rewards for earlier skills independently of whether later goals require them. The identifier comparison combines effects on learning and on behavior selection at evaluation. Removing boundaries also changes exploration, optimization, and EWC consolidation timing.

\paragraph{Evaluation for continued use.}
The same history can fit several goals in \DR{}, while several identifiers can denote the same game in \MINATAR{}. Game weights determine whether the choice of visit identifier can reverse the Replay--EWC ranking (Table~\ref{tab:visit_scores}). Evaluation should therefore specify the joint distribution of tasks and cues. For retention comparisons, hold each cue fixed across checkpoints and report how well agents learn intervening tasks under the same interaction budget.



{
\small
\bibliographystyle{plain}
\bibliography{references}
}

\newpage
\appendix
\section{Protocol and Normalization}
\label{app:limitations}
\label{app:benchmark_governance}

\begingroup
\raggedbottom

\makeatletter

\newcommand{\SBfirstcurve}[1]{%
  \includegraphics[
    width=.96\linewidth,
    height=.24\textheight,
    keepaspectratio
  ]{figures/curves/p\ifnum#1<10 0\fi#1.pdf}\par
}

\newcommand{\SBcurve}[1]{%
  \includegraphics[
    width=\linewidth,
    height=.285\textheight,
    keepaspectratio
  ]{figures/curves/p\ifnum#1<10 0\fi#1.pdf}\par
}
\newenvironment{SBappendixblock}[1]{%
  \par\addvspace{.4\baselineskip}%
  \noindent\begin{minipage}{\linewidth}%
  \def\@captype{#1}\centering
}{%
  \end{minipage}\par\addvspace{.4\baselineskip}%
}

\makeatother

\paragraph{Reset reference and score normalization.}
To place returns on a comparable scale across phases, we construct a reset reference for each stream by training a fresh \TIL{} PQN from scratch in every phase (Table~\ref{tab:reset_eval_endphase}). On \MINATAR{} and the \CR{} and \DI{} streams, every reset denominator is positive, so the reference's mean normalized \EndOfPhaseReturn equals 1.00 by construction. On the \DR{} stream, the reset reference succeeds on seven of twelve targets at phase end. Supplementary normalized scores replace any denominator at or below $10^{-6}$ with one, yielding $7/12$ for reset \EndOfPhaseReturn. Other methods occasionally succeed when the reference scores zero; on Make Wood Pickaxe, \TIL{} and \CIL{} PQN succeeded in 12 and 14 of 1,280 phase-end episodes, respectively.

\paragraph{Episode evaluation.}
After each phase, we reset the environment and recurrent state for every evaluation task and select the valid action with the largest Q-value using the main policy. Returns are averaged over the first episode in each parallel environment, retaining only episodes that terminate within 1,000 steps (including those ending on step 1,000) and assigning zero if no episode completes. Across all 106 evaluated configurations, every evaluation contained at least one completed episode. Minimum completion fractions across seeds, training endpoints, and evaluation tasks were 100\% on the \CR{} and \MINATAR{} streams, 99.22\% on the \DR{} stream, and 89.45\% on the \DI{} stream. On the \DI{} stream, excluding episodes that exceed the 1,000-step horizon can affect comparisons whenever policies differ in survival time.

\begin{table}[htbp]
\centering
\caption{Reset reference (\texttt{PQN\_reset}) summary across the four streams in \BenchName{} (mean $\pm$ sample SD over 5 seeds). Training AUC reports \texttt{auc\_per\_frame} for Craftax and \texttt{auc\_per\_covered\_frame} for \MINATAR{}.}
\label{tab:reset_eval_endphase}
\small
\setlength{\tabcolsep}{6pt}
\renewcommand{\arraystretch}{1.18}
\resizebox{\linewidth}{!}{%
\begin{tabular}{lcccccc}
\toprule
Stream & Phases & Raw EoP & Raw FR & Norm.\ EoP & Norm.\ FR & Training AUC / Frame \\
\midrule
\MINATAR{} & 9  & 85.48 ($\pm$ 0.83) & 7.58 ($\pm$ 0.41) & 1.00 ($\pm$ 0.01) & 0.11 ($\pm$ 0.00) & 39.72 ($\pm$ 0.75) \\
\CR{}      & 12 & 5.72 ($\pm$ 0.02) & 5.68 ($\pm$ 0.06) & 1.00 ($\pm$ 0.00) & 0.99 ($\pm$ 0.01) & 3.88 ($\pm$ 0.07) \\
\DR{}      & 12 & 0.53 ($\pm$ 0.04) & 0.01 ($\pm$ 0.02) & 0.58 ($\pm$ 0.11) & 0.01 ($\pm$ 0.02) & 0.43 ($\pm$ 0.03) \\
\DI{}      & 8  & 22.92 ($\pm$ 0.66) & 6.01 ($\pm$ 0.64) & 1.00 ($\pm$ 0.04) & 0.26 ($\pm$ 0.03) & 17.56 ($\pm$ 0.66) \\
\bottomrule
\end{tabular}%
}
\end{table}

\section{Evaluation Statistics and Training Returns}
\label{app:metrics}
\label{app:main_numeric_support}

\paragraph{Per-seed means and pooled interquartile means.}

Figure~\ref{fig:heatmap} and Tables~\ref{tab:metric_FR} and~\ref{tab:metric_EOR} report five-seed means and sample standard deviations, treating each complete training run as a single observation. Following robust deep RL evaluation practices~\citep{agarwal2021deep}, Table~\ref{tab:iqm_FR} summarizes pooled normalized scores across seeds and phases via the interquartile mean (IQM). These IQMs are descriptive point estimates rather than independent samples because scores from the same seed share one training trajectory and all final scores for a seed come from a single policy. On the \DR{} stream, the IQM tables use the reference-normalized scale from Appendix~\ref{app:benchmark_governance} rather than raw success rates, so differences from Table~\ref{tab:main_grid} reflect both rescaling and trimming.

\begin{figure}[!htbp]
\centering
\includegraphics[width=.95\linewidth]{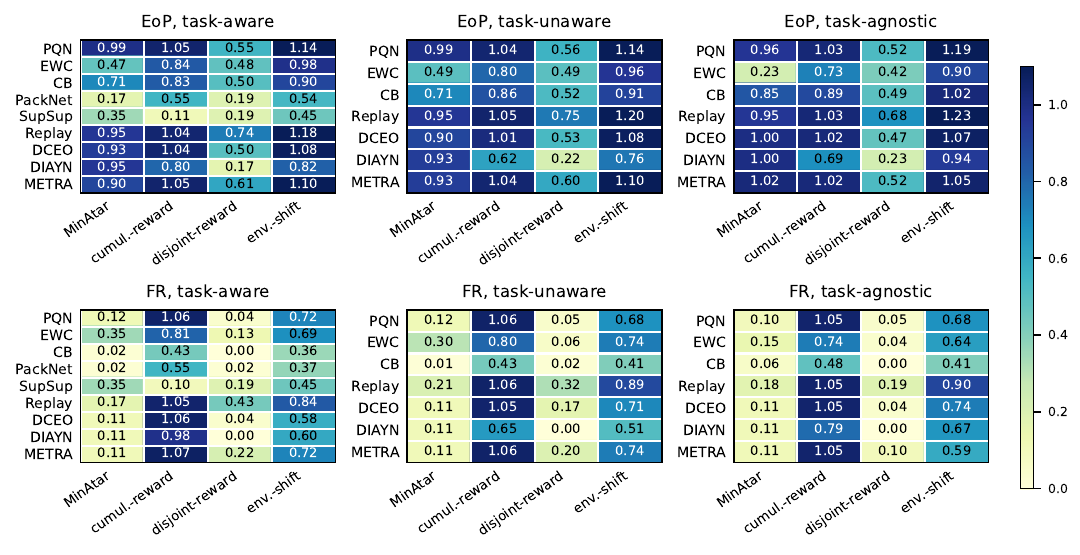}
\caption{Overview of five-seed mean EoP (top) and FR (bottom) for every method and regime, corresponding to Tables~\ref{tab:metric_EOR} and~\ref{tab:metric_FR}. Disjoint-reward entries are raw success rates, and the other streams are reset-normalized. Darker cells indicate higher scores.}
\label{fig:heatmap}
\end{figure}

\begin{table}[htbp]
\centering
\small
\renewcommand{\arraystretch}{0.7}
\setlength{\tabcolsep}{3pt}
\setlength{\aboverulesep}{0.35ex}
\setlength{\belowrulesep}{0.35ex}
\caption{FR by method and regime (five-seed mean $\pm$ sample SD, rounded to two decimals). Disjoint rewards use raw success rates. The other three streams use reset-normalized returns. Bold marks the highest mean within each stream and regime, including ties after rounding.}
\label{tab:metric_FR}
\resizebox{\linewidth}{!}{%
\begin{tabular}{llcccc}
\toprule
Regime & Method & \MINATAR{} & \CR{} & \DR{} & \DI{} \\
\midrule
\multirow{9}{*}{\TIL{}} & PQN & 0.12 ($\pm$ 0.00) & 1.06 ($\pm$ 0.00) & 0.04 ($\pm$ 0.04) & 0.72 ($\pm$ 0.20) \\
 & EWC & \textbf{0.35 ($\pm$ 0.03)} & 0.81 ($\pm$ 0.05) & 0.13 ($\pm$ 0.06) & 0.69 ($\pm$ 0.06) \\
 & CB & 0.02 ($\pm$ 0.01) & 0.43 ($\pm$ 0.18) & 0.00 ($\pm$ 0.00) & 0.36 ($\pm$ 0.03) \\
 & PackNet & 0.02 ($\pm$ 0.02) & 0.55 ($\pm$ 0.10) & 0.02 ($\pm$ 0.04) & 0.37 ($\pm$ 0.05) \\
 & SupSup & \textbf{0.35 ($\pm$ 0.01)} & 0.10 ($\pm$ 0.01) & 0.19 ($\pm$ 0.07) & 0.45 ($\pm$ 0.03) \\
 & Replay & 0.17 ($\pm$ 0.02) & 1.05 ($\pm$ 0.01) & \textbf{0.43 ($\pm$ 0.07)} & \textbf{0.84 ($\pm$ 0.04)} \\
 & DCEO & 0.11 ($\pm$ 0.00) & 1.06 ($\pm$ 0.00) & 0.04 ($\pm$ 0.05) & 0.58 ($\pm$ 0.25) \\
 & DIAYN & 0.11 ($\pm$ 0.00) & 0.98 ($\pm$ 0.07) & 0.00 ($\pm$ 0.00) & 0.60 ($\pm$ 0.28) \\
 & METRA & 0.11 ($\pm$ 0.00) & \textbf{1.07 ($\pm$ 0.00)} & 0.22 ($\pm$ 0.17) & 0.72 ($\pm$ 0.22) \\
\midrule
\multirow{7}{*}{\CIL{}} & PQN & 0.12 ($\pm$ 0.01) & \textbf{1.06 ($\pm$ 0.00)} & 0.05 ($\pm$ 0.04) & 0.68 ($\pm$ 0.17) \\
 & EWC & \textbf{0.30 ($\pm$ 0.05)} & 0.80 ($\pm$ 0.02) & 0.06 ($\pm$ 0.03) & 0.74 ($\pm$ 0.05) \\
 & CB & 0.01 ($\pm$ 0.01) & 0.43 ($\pm$ 0.15) & 0.02 ($\pm$ 0.05) & 0.41 ($\pm$ 0.09) \\
 & Replay & 0.21 ($\pm$ 0.05) & \textbf{1.06 ($\pm$ 0.00)} & \textbf{0.32 ($\pm$ 0.01)} & \textbf{0.89 ($\pm$ 0.04)} \\
 & DCEO & 0.11 ($\pm$ 0.01) & 1.05 ($\pm$ 0.02) & 0.17 ($\pm$ 0.10) & 0.71 ($\pm$ 0.24) \\
 & DIAYN & 0.11 ($\pm$ 0.01) & 0.65 ($\pm$ 0.42) & 0.00 ($\pm$ 0.00) & 0.51 ($\pm$ 0.28) \\
 & METRA & 0.11 ($\pm$ 0.01) & \textbf{1.06 ($\pm$ 0.01)} & 0.20 ($\pm$ 0.07) & 0.74 ($\pm$ 0.24) \\
\midrule
\multirow{7}{*}{\LL{}} & PQN & 0.10 ($\pm$ 0.02) & \textbf{1.05 ($\pm$ 0.00)} & 0.05 ($\pm$ 0.04) & 0.68 ($\pm$ 0.18) \\
 & EWC & 0.15 ($\pm$ 0.08) & 0.74 ($\pm$ 0.04) & 0.04 ($\pm$ 0.03) & 0.64 ($\pm$ 0.04) \\
 & CB & 0.06 ($\pm$ 0.03) & 0.48 ($\pm$ 0.27) & 0.00 ($\pm$ 0.00) & 0.41 ($\pm$ 0.05) \\
 & Replay & \textbf{0.18 ($\pm$ 0.08)} & \textbf{1.05 ($\pm$ 0.00)} & \textbf{0.19 ($\pm$ 0.16)} & \textbf{0.90 ($\pm$ 0.05)} \\
 & DCEO & 0.11 ($\pm$ 0.01) & \textbf{1.05 ($\pm$ 0.01)} & 0.04 ($\pm$ 0.04) & 0.74 ($\pm$ 0.06) \\
 & DIAYN & 0.11 ($\pm$ 0.01) & 0.79 ($\pm$ 0.25) & 0.00 ($\pm$ 0.00) & 0.67 ($\pm$ 0.24) \\
 & METRA & 0.11 ($\pm$ 0.01) & \textbf{1.05 ($\pm$ 0.01)} & 0.10 ($\pm$ 0.05) & 0.59 ($\pm$ 0.24) \\
\bottomrule
\end{tabular}%
}
\end{table}

\begin{table}[htbp]
\centering
\small
\renewcommand{\arraystretch}{0.7}
\setlength{\tabcolsep}{3pt}
\setlength{\aboverulesep}{0.35ex}
\setlength{\belowrulesep}{0.35ex}
\caption{EoP by method and regime (five-seed mean $\pm$ sample SD, rounded to two decimals). Disjoint rewards use raw success rates. The other three streams use reset-normalized returns. Bold marks the highest mean within each stream and regime, including ties after rounding.}
\label{tab:metric_EOR}
\resizebox{\linewidth}{!}{%
\begin{tabular}{llcccc}
\toprule
Regime & Method & \MINATAR{} & \CR{} & \DR{} & \DI{} \\
\midrule
\multirow{9}{*}{\TIL{}} & PQN & \textbf{0.99 ($\pm$ 0.01)} & \textbf{1.05 ($\pm$ 0.01)} & 0.55 ($\pm$ 0.04) & 1.14 ($\pm$ 0.05) \\
 & EWC & 0.47 ($\pm$ 0.03) & 0.84 ($\pm$ 0.04) & 0.48 ($\pm$ 0.02) & 0.98 ($\pm$ 0.02) \\
 & CB & 0.71 ($\pm$ 0.02) & 0.83 ($\pm$ 0.03) & 0.50 ($\pm$ 0.03) & 0.90 ($\pm$ 0.04) \\
 & PackNet & 0.17 ($\pm$ 0.06) & 0.55 ($\pm$ 0.07) & 0.19 ($\pm$ 0.05) & 0.54 ($\pm$ 0.05) \\
 & SupSup & 0.35 ($\pm$ 0.01) & 0.11 ($\pm$ 0.01) & 0.19 ($\pm$ 0.07) & 0.45 ($\pm$ 0.03) \\
 & Replay & 0.95 ($\pm$ 0.02) & 1.04 ($\pm$ 0.03) & \textbf{0.74 ($\pm$ 0.00)} & \textbf{1.18 ($\pm$ 0.01)} \\
 & DCEO & 0.93 ($\pm$ 0.03) & 1.04 ($\pm$ 0.01) & 0.50 ($\pm$ 0.06) & 1.08 ($\pm$ 0.03) \\
 & DIAYN & 0.95 ($\pm$ 0.02) & 0.80 ($\pm$ 0.16) & 0.17 ($\pm$ 0.06) & 0.82 ($\pm$ 0.26) \\
 & METRA & 0.90 ($\pm$ 0.07) & \textbf{1.05 ($\pm$ 0.01)} & 0.61 ($\pm$ 0.05) & 1.10 ($\pm$ 0.04) \\
\midrule
\multirow{7}{*}{\CIL{}} & PQN & \textbf{0.99 ($\pm$ 0.02)} & 1.04 ($\pm$ 0.01) & 0.56 ($\pm$ 0.04) & 1.14 ($\pm$ 0.03) \\
 & EWC & 0.49 ($\pm$ 0.03) & 0.80 ($\pm$ 0.03) & 0.49 ($\pm$ 0.00) & 0.96 ($\pm$ 0.01) \\
 & CB & 0.71 ($\pm$ 0.07) & 0.86 ($\pm$ 0.02) & 0.52 ($\pm$ 0.02) & 0.91 ($\pm$ 0.04) \\
 & Replay & 0.95 ($\pm$ 0.01) & \textbf{1.05 ($\pm$ 0.00)} & \textbf{0.75 ($\pm$ 0.00)} & \textbf{1.20 ($\pm$ 0.04)} \\
 & DCEO & 0.90 ($\pm$ 0.01) & 1.01 ($\pm$ 0.06) & 0.53 ($\pm$ 0.12) & 1.08 ($\pm$ 0.03) \\
 & DIAYN & 0.93 ($\pm$ 0.05) & 0.62 ($\pm$ 0.33) & 0.22 ($\pm$ 0.05) & 0.76 ($\pm$ 0.23) \\
 & METRA & 0.93 ($\pm$ 0.03) & 1.04 ($\pm$ 0.01) & 0.60 ($\pm$ 0.04) & 1.10 ($\pm$ 0.02) \\
\midrule
\multirow{7}{*}{\LL{}} & PQN & 0.96 ($\pm$ 0.05) & \textbf{1.03 ($\pm$ 0.01)} & 0.52 ($\pm$ 0.04) & 1.19 ($\pm$ 0.01) \\
 & EWC & 0.23 ($\pm$ 0.09) & 0.73 ($\pm$ 0.04) & 0.42 ($\pm$ 0.01) & 0.90 ($\pm$ 0.02) \\
 & CB & 0.85 ($\pm$ 0.09) & 0.89 ($\pm$ 0.03) & 0.49 ($\pm$ 0.06) & 1.02 ($\pm$ 0.08) \\
 & Replay & 0.95 ($\pm$ 0.05) & \textbf{1.03 ($\pm$ 0.01)} & \textbf{0.68 ($\pm$ 0.09)} & \textbf{1.23 ($\pm$ 0.02)} \\
 & DCEO & 1.00 ($\pm$ 0.03) & 1.02 ($\pm$ 0.02) & 0.47 ($\pm$ 0.08) & 1.07 ($\pm$ 0.01) \\
 & DIAYN & 1.00 ($\pm$ 0.03) & 0.69 ($\pm$ 0.24) & 0.23 ($\pm$ 0.07) & 0.94 ($\pm$ 0.22) \\
 & METRA & \textbf{1.02 ($\pm$ 0.01)} & 1.02 ($\pm$ 0.02) & 0.52 ($\pm$ 0.06) & 1.05 ($\pm$ 0.01) \\
\bottomrule
\end{tabular}%
}
\end{table}

\begin{table}[htbp]
\centering
\footnotesize
\setlength{\tabcolsep}{2.5pt}
\renewcommand{\arraystretch}{0.75}
\caption{Interquartile mean (IQM) of normalized EoP and FR scores pooled over seeds and phases (CR: cumulative-reward, DR: disjoint-reward, ES: environment-shift). All four streams use the fixed reference divisors in Appendix~\ref{app:benchmark_governance}.}
\label{tab:iqm_FR}\label{tab:iqm_EOR}
\resizebox{\linewidth}{!}{%
\begin{tabular}{ll cccc @{\hspace{8pt}} cccc}
\toprule
 & & \multicolumn{4}{c}{EoP (IQM)} & \multicolumn{4}{c}{FR (IQM)} \\
\cmidrule(lr){3-6}\cmidrule(lr){7-10}
Regime & Method & MinAtar & CR & DR & ES & MinAtar & CR & DR & ES \\
\midrule
\multirow{9}{*}{\TIL{}} & PQN & 0.99 & 1.05 & 0.62 & 1.11 & 0.00 & 1.07 & 0.00 & 0.78 \\
 & EWC & 0.41 & 0.86 & 0.47 & 1.00 & 0.26 & 0.82 & 0.00 & 0.78 \\
 & CB & 0.83 & 0.95 & 0.56 & 0.93 & 0.01 & 0.38 & 0.00 & 0.29 \\
 & PackNet & 0.08 & 0.62 & 0.00 & 0.58 & 0.00 & 0.60 & 0.00 & 0.36 \\
 & SupSup & 0.31 & 0.01 & 0.00 & 0.38 & 0.31 & 0.01 & 0.00 & 0.38 \\
 & Replay & 0.95 & 1.04 & 1.00 & 1.16 & 0.06 & 1.05 & 0.37 & 0.91 \\
 & DCEO & 0.93 & 1.04 & 0.50 & 1.08 & 0.00 & 1.07 & 0.00 & 0.59 \\
 & DIAYN & 0.97 & 0.87 & 0.00 & 0.86 & 0.00 & 1.00 & 0.00 & 0.59 \\
 & METRA & 0.96 & 1.04 & 0.73 & 1.09 & 0.00 & 1.07 & 0.03 & 0.78 \\
\midrule
\multirow{7}{*}{\CIL{}} & PQN & 0.99 & 1.04 & 0.63 & 1.12 & 0.00 & 1.07 & 0.00 & 0.73 \\
 & EWC & 0.41 & 0.81 & 0.49 & 0.98 & 0.23 & 0.81 & 0.00 & 0.83 \\
 & CB & 0.85 & 0.97 & 0.57 & 0.95 & 0.00 & 0.36 & 0.00 & 0.37 \\
 & Replay & 0.95 & 1.05 & 1.00 & 1.17 & 0.09 & 1.07 & 0.15 & 0.94 \\
 & DCEO & 0.91 & 1.03 & 0.57 & 1.09 & 0.01 & 1.06 & 0.03 & 0.78 \\
 & DIAYN & 0.97 & 0.69 & 0.00 & 0.79 & 0.00 & 0.75 & 0.00 & 0.45 \\
 & METRA & 0.97 & 1.04 & 0.70 & 1.09 & 0.00 & 1.06 & 0.08 & 0.82 \\
\midrule
\multirow{7}{*}{\LL{}} & PQN & 0.99 & 1.03 & 0.56 & 1.15 & 0.00 & 1.06 & 0.00 & 0.75 \\
 & EWC & 0.21 & 0.73 & 0.35 & 0.89 & 0.13 & 0.74 & 0.00 & 0.72 \\
 & CB & 0.96 & 1.00 & 0.48 & 1.02 & 0.00 & 0.42 & 0.00 & 0.36 \\
 & Replay & 0.98 & 1.03 & 0.86 & 1.18 & 0.04 & 1.06 & 0.02 & 0.97 \\
 & DCEO & 1.01 & 1.02 & 0.44 & 1.06 & 0.00 & 1.05 & 0.00 & 0.81 \\
 & DIAYN & 1.02 & 0.74 & 0.00 & 1.01 & 0.00 & 0.86 & 0.00 & 0.71 \\
 & METRA & 1.01 & 1.03 & 0.54 & 1.05 & 0.00 & 1.06 & 0.00 & 0.58 \\
\bottomrule
\end{tabular}%
}
\end{table}

\paragraph{Frame-weighted training return.}
Online returns under each method's behavior policy are reported in Table~\ref{tab:metric_AUC}. On Craftax, we extend the first logged return back to frame zero, integrate logged values via the trapezoidal rule, and divide by the number of primary training frames. On \MINATAR{}, we average completed-episode returns within each phase over windows of up to 128 updates and weight each window by its frame span. Across all 23 main-grid \MINATAR{} configurations, windows containing completed episodes covered all 135,032,832 frames in every seed.

\begin{table}[htbp]
\centering
\small
\setlength{\tabcolsep}{6pt}
\renewcommand{\arraystretch}{1.15}
\caption{Frame-weighted raw training return (five-seed mean $\pm$ sample SD). Craftax uses trapezoidal integration. MinAtar weights each window’s mean episode return by its frame span. Bold marks the highest mean at the precision shown.}
\label{tab:metric_AUC}
\begin{tabular}{llcccc}
\toprule
Regime & Method & \MINATAR{} & \CR{} & \DR{} & \DI{} \\
\midrule
\multirow{9}{*}{\TIL{}} & PQN & \textbf{40.52 ($\pm$ 0.48)} & \textbf{5.72 ($\pm$ 0.04)} & 0.47 ($\pm$ 0.03) & 23.07 ($\pm$ 0.51) \\
 & EWC & 18.81 ($\pm$ 0.31) & 4.08 ($\pm$ 0.26) & 0.42 ($\pm$ 0.01) & 20.13 ($\pm$ 0.63) \\
 & CB & 36.92 ($\pm$ 0.64) & 5.67 ($\pm$ 0.02) & 0.50 ($\pm$ 0.02) & 22.64 ($\pm$ 0.18) \\
 & PackNet & 20.97 ($\pm$ 0.37) & 3.20 ($\pm$ 0.22) & 0.37 ($\pm$ 0.02) & 18.57 ($\pm$ 0.18) \\
 & SupSup & 14.63 ($\pm$ 0.77) & 0.20 ($\pm$ 0.02) & 0.17 ($\pm$ 0.06) & 7.30 ($\pm$ 0.53) \\
 & Replay & 40.47 ($\pm$ 0.62) & 5.64 ($\pm$ 0.20) & \textbf{0.69 ($\pm$ 0.00)} & \textbf{23.48 ($\pm$ 0.30)} \\
 & DCEO & 19.62 ($\pm$ 0.79) & 5.52 ($\pm$ 0.09) & 0.44 ($\pm$ 0.04) & 21.54 ($\pm$ 0.71) \\
 & DIAYN & 24.85 ($\pm$ 0.87) & 4.12 ($\pm$ 0.72) & 0.15 ($\pm$ 0.06) & 15.17 ($\pm$ 5.37) \\
 & METRA & 23.83 ($\pm$ 1.06) & 5.60 ($\pm$ 0.06) & 0.52 ($\pm$ 0.02) & 21.97 ($\pm$ 0.79) \\
\midrule
\multirow{7}{*}{\CIL{}} & PQN & 39.97 ($\pm$ 0.76) & 5.67 ($\pm$ 0.07) & 0.47 ($\pm$ 0.03) & 23.22 ($\pm$ 0.35) \\
 & EWC & 19.55 ($\pm$ 0.94) & 3.84 ($\pm$ 0.14) & 0.43 ($\pm$ 0.01) & 20.05 ($\pm$ 0.28) \\
 & CB & 36.98 ($\pm$ 1.02) & 5.65 ($\pm$ 0.04) & 0.51 ($\pm$ 0.02) & 22.95 ($\pm$ 0.30) \\
 & Replay & \textbf{40.51 ($\pm$ 0.86)} & \textbf{5.73 ($\pm$ 0.01)} & \textbf{0.69 ($\pm$ 0.00)} & \textbf{23.97 ($\pm$ 0.29)} \\
 & DCEO & 18.89 ($\pm$ 0.61) & 5.34 ($\pm$ 0.33) & 0.48 ($\pm$ 0.10) & 21.67 ($\pm$ 0.65) \\
 & DIAYN & 24.32 ($\pm$ 0.98) & 3.00 ($\pm$ 1.98) & 0.20 ($\pm$ 0.04) & 13.82 ($\pm$ 4.63) \\
 & METRA & 24.18 ($\pm$ 0.66) & 5.53 ($\pm$ 0.10) & 0.53 ($\pm$ 0.01) & 22.22 ($\pm$ 0.73) \\
\midrule
\multirow{7}{*}{\LL{}} & PQN & 53.36 ($\pm$ 3.83) & 5.83 ($\pm$ 0.06) & 0.47 ($\pm$ 0.02) & 24.72 ($\pm$ 0.32) \\
 & EWC & 13.82 ($\pm$ 3.39) & 3.70 ($\pm$ 0.23) & 0.40 ($\pm$ 0.01) & 19.50 ($\pm$ 0.48) \\
 & CB & 49.03 ($\pm$ 1.47) & 5.75 ($\pm$ 0.05) & 0.47 ($\pm$ 0.02) & 23.86 ($\pm$ 0.42) \\
 & Replay & \textbf{58.99 ($\pm$ 1.46)} & \textbf{5.88 ($\pm$ 0.07)} & \textbf{0.65 ($\pm$ 0.08)} & \textbf{25.62 ($\pm$ 0.66)} \\
 & DCEO & 36.94 ($\pm$ 0.98) & 5.71 ($\pm$ 0.16) & 0.43 ($\pm$ 0.06) & 22.72 ($\pm$ 0.71) \\
 & DIAYN & 43.44 ($\pm$ 0.22) & 3.54 ($\pm$ 1.47) & 0.22 ($\pm$ 0.06) & 19.79 ($\pm$ 5.55) \\
 & METRA & 41.76 ($\pm$ 1.11) & 5.77 ($\pm$ 0.13) & 0.48 ($\pm$ 0.04) & 22.68 ($\pm$ 0.64) \\
\bottomrule
\end{tabular}
\end{table}

\paragraph{Boundary-aware PQN variants.}
Table~\ref{tab:p43_overview} reports both \EndOfPhaseReturn and \FinalReturn (with sample SDs) for the four boundary-aware PQN variants summarized in Table~\ref{tab:pqn_task_info_ablation}.

\begin{table}[htbp]\centering
\renewcommand{\arraystretch}{1.18}\small
\setlength{\tabcolsep}{3pt}
\caption{Boundary-aware PQN configurations. Each pair gives EoP and FR (five-seed mean $\pm$ sample SD). Disjoint rewards use raw success rates. Bold marks the highest FR per stream.}
\label{tab:p43_overview}
\label{tab:task_id}
\resizebox{\linewidth}{!}{%
\begin{tabular}{lcccccccc}
\toprule
Variant & \multicolumn{2}{c}{\MINATAR{}} & \multicolumn{2}{c}{\CR{}} & \multicolumn{2}{c}{\DR{}} & \multicolumn{2}{c}{\DI{}} \\
\cmidrule(lr){2-3} \cmidrule(lr){4-5} \cmidrule(lr){6-7} \cmidrule(lr){8-9}
 & EoP & FR & EoP & FR & EoP & FR & EoP & FR \\
\midrule
PQN (\TIL{}) & 0.99{\scriptsize$\pm$0.01} & 0.12{\scriptsize$\pm$0.00} & 1.05{\scriptsize$\pm$0.01} & \textbf{1.06{\scriptsize$\pm$0.00}} & 0.55{\scriptsize$\pm$0.04} & 0.04{\scriptsize$\pm$0.04} & 1.14{\scriptsize$\pm$0.05} & \textbf{0.72{\scriptsize$\pm$0.20}} \\
PQN (\CIL{}) & 0.99{\scriptsize$\pm$0.02} & 0.12{\scriptsize$\pm$0.01} & 1.04{\scriptsize$\pm$0.01} & \textbf{1.06{\scriptsize$\pm$0.00}} & 0.56{\scriptsize$\pm$0.04} & \textbf{0.05{\scriptsize$\pm$0.04}} & 1.14{\scriptsize$\pm$0.03} & 0.68{\scriptsize$\pm$0.17} \\
\texttt{PQN\_MH} (\TIL{}) & 1.01{\scriptsize$\pm$0.01} & \textbf{0.16{\scriptsize$\pm$0.06}} & 1.05{\scriptsize$\pm$0.00} & 0.11{\scriptsize$\pm$0.01} & 0.54{\scriptsize$\pm$0.04} & 0.03{\scriptsize$\pm$0.04} & 1.06{\scriptsize$\pm$0.04} & 0.26{\scriptsize$\pm$0.01} \\
\texttt{PQN\_reset} (\TIL{}) & 1.00{\scriptsize$\pm$0.01} & 0.11{\scriptsize$\pm$0.00} & 1.00{\scriptsize$\pm$0.00} & 0.99{\scriptsize$\pm$0.01} & 0.53{\scriptsize$\pm$0.04} & 0.01{\scriptsize$\pm$0.02} & 1.00{\scriptsize$\pm$0.04} & 0.26{\scriptsize$\pm$0.03} \\
\bottomrule
\end{tabular}%
}
\end{table}

\section{Ablation on Number of Options}
\label{app:num_options}
\label{sec:exp_representation}

To test sensitivity to option-bank size, we vary the number of signed directions available to DCEO on the \TIL{} \DR{} stream while holding the Laplacian representation dimension fixed at five (Table~\ref{tab:number_options}). Eight options attain the highest DCEO \EndOfPhaseReturn mean (0.4967), remaining below standard PQN (0.5496). Two options attain the highest \FinalReturn mean (0.0615), followed by four (0.0556) and eight (0.0394), though differences are small relative to seed standard deviation.

\begin{table}[htbp]\centering
\renewcommand{\arraystretch}{1.18}\small
\setlength{\tabcolsep}{4pt}
\caption{Option-count ablation for DCEO on \DR{} under \TIL{} (mean $\pm$ sample SD over 5 seeds). All DCEO configurations learn a five-dimensional Laplacian representation $\phi$ (skipping coordinate~0) and enable 1, 2, or 4 signed direction pairs ($|\Omega|\in\{2,4,8\}$). The $|\Omega|=0$ baseline is standard PQN. Bold marks the highest \FinalReturn{}.}
\label{tab:p42_overview}
\label{tab:number_options}
\begin{tabular}{lccccc}
\toprule
Method & $|\Omega|$ & Raw EoP & Raw FR & Norm.\ EoP & Norm.\ FR \\
\midrule
PQN (no options) & $0$ & 0.5496 ($\pm$ 0.0409) & 0.0365 ($\pm$ 0.0423) & 0.6316 ($\pm$ 0.1030) & 0.0445 ($\pm$ 0.0516) \\
DCEO & $2$ & 0.4639 ($\pm$ 0.0464) & \textbf{0.0615 ($\pm$ 0.0527)} & 0.5177 ($\pm$ 0.0766) & \textbf{0.0618 ($\pm$ 0.0530)} \\
DCEO & $4$ & 0.4299 ($\pm$ 0.1598) & 0.0556 ($\pm$ 0.0491) & 0.4579 ($\pm$ 0.1969) & 0.0556 ($\pm$ 0.0491) \\
DCEO (default) & $8$ & 0.4967 ($\pm$ 0.0584) & 0.0394 ($\pm$ 0.0480) & 0.5505 ($\pm$ 0.1153) & 0.0395 ($\pm$ 0.0481) \\
\bottomrule
\end{tabular}
\end{table}

\section{Hybrid Temporal-Abstraction and Continual-Learning Methods}
\label{app:hybrid_methods}

Four hybrid configurations pair option- or skill-guided exploration with continual learning under the \TIL{} regime, evaluating DCEO with EWC and DIAYN with Replay on \MINATAR{} and the \DI{} stream (Table~\ref{tab:p5_overview}). Table~\ref{tab:p5_overview} reports five-seed mean \EndOfPhaseReturn and \FinalReturn alongside the standalone PQN, continual learning, and exploration baselines from the main grid.

\begin{table}[htbp]\centering
\renewcommand{\arraystretch}{1.18}\small
\setlength{\tabcolsep}{6pt}
\caption{Hybrid temporal-abstraction and continual-learning methods under \TIL{} on \MINATAR{} and \DI{} (normalized mean $\pm$ sample SD over 5 seeds). Bold marks the highest \FinalReturn{} per stream.}
\label{tab:p5_overview}
\begin{tabular}{lcccc}
\toprule
Method & \multicolumn{2}{c}{\MINATAR{}} & \multicolumn{2}{c}{\DI{}} \\
\cmidrule(lr){2-3} \cmidrule(lr){4-5}
 & EoP & FR & EoP & FR \\
\midrule
PQN & 0.99{\scriptsize$\pm$0.01} & 0.12{\scriptsize$\pm$0.00} & 1.14{\scriptsize$\pm$0.05} & 0.72{\scriptsize$\pm$0.20} \\
PQN + EWC & 0.47{\scriptsize$\pm$0.03} & \textbf{0.35{\scriptsize$\pm$0.03}} & 0.98{\scriptsize$\pm$0.02} & 0.69{\scriptsize$\pm$0.06} \\
PQN + Replay & 0.95{\scriptsize$\pm$0.02} & 0.17{\scriptsize$\pm$0.02} & 1.18{\scriptsize$\pm$0.01} & 0.84{\scriptsize$\pm$0.04} \\
DCEO & 0.93{\scriptsize$\pm$0.03} & 0.11{\scriptsize$\pm$0.00} & 1.08{\scriptsize$\pm$0.03} & 0.58{\scriptsize$\pm$0.25} \\
DIAYN & 0.95{\scriptsize$\pm$0.02} & 0.11{\scriptsize$\pm$0.00} & 0.82{\scriptsize$\pm$0.26} & 0.60{\scriptsize$\pm$0.28} \\
\midrule
DCEO + EWC & 0.43{\scriptsize$\pm$0.03} & 0.30{\scriptsize$\pm$0.04} & 0.95{\scriptsize$\pm$0.02} & 0.66{\scriptsize$\pm$0.04} \\
DIAYN + Replay & 0.89{\scriptsize$\pm$0.01} & 0.17{\scriptsize$\pm$0.03} & 1.15{\scriptsize$\pm$0.04} & \textbf{0.90{\scriptsize$\pm$0.02}} \\
\bottomrule
\end{tabular}
\end{table}

\section{Implementation and Reproducibility}
\label{app:implementation}
\label{app:reproducibility}

The \BenchName{} source code, experimental configurations,
raw evaluation results, and analysis scripts will be
made publicly available at
\url{https://github.com/Shiien/shift_bench}.

\subsection{Reconstructing \TIL{} \MINATAR{} PQN Final Return}
\label{app:worked_fr}

Averaged over seeds and visits within each game, the reset denominators are 99.90313 for Breakout, 27.57864 for Freeway, 161.30000 for Space Invaders, and 64.31563 for Asterix (rounded to five decimals). Dividing each raw final return in Table~\ref{tab:worked_fr} by its game denominator and averaging the nine quotients within each seed, then averaging across the five seeds, yields 0.116596, matching the 0.12 \FinalReturn reported in Table~\ref{tab:main_grid}. For both jobs, all three Freeway columns recorded 100\% completion and a mean episode length of 1,000 at every training endpoint in every seed.

\begin{table}[htbp]
\centering
\caption{Exact raw returns of the final \TIL{} PQN policy on \MINATAR{} (averaged over 128 parallel environments per seed). B, F, S, and A denote Breakout, Freeway, Space Invaders, and Asterix, and the digit gives the phase index starting at one. Each column receives equal weight in \FinalReturn.}
\label{tab:worked_fr}
\small
\setlength{\tabcolsep}{3pt}
\begin{tabular}{rrrrrrrrrr}
\toprule
Seed & B1 & F2 & B3 & F4 & S5 & B6 & F7 & S8 & A9 \\
\midrule
0 & 0 & 0.1171875 & 0 & 0.0703125 & 7 & 0 & 0.1171875 & 7 & 61.921875 \\
1 & 0 & 0.046875 & 0 & 0.015625 & 1 & 0 & 0 & 1 & 68.9375 \\
2 & 0.53125 & 0 & 0.5703125 & 0 & 1 & 0.5234375 & 0 & 1 & 67.3359375 \\
3 & 0 & 0 & 0 & 0 & 3 & 0 & 0.0078125 & 3 & 61.90625 \\
4 & 0 & 0 & 0 & 0 & 3 & 0 & 0 & 3 & 63.46875 \\
\bottomrule
\end{tabular}
\end{table}

\section{Hyperparameters, Task Sequences, and Hardware}
\label{app:hyper}

\paragraph{Training.}
All methods share a 256-unit LSTM backbone, with rollout sizes, exploration schedules, and auxiliary-method settings listed in Table~\ref{tab:hyperparams}. In both boundary-aware regimes (\TIL{} and \CIL{}), the learning rates for the main and option PQNs restart at $3\times10^{-4}$ and decay linearly toward $10^{-20}$ over each phase, whereas under \LL{} training both rates remain constant at $3\times10^{-4}$. Auxiliary encoders and the DIAYN discriminator use Adam at $10^{-3}$. During \LL{} \MINATAR{} training, each game retains its environment state between visits and the agent carries its recurrent state across games; during \LL{} Craftax training, a phase switch updates the active reward target or starting floor in the retained environment. Each GPU runs five independent seeds concurrently with separate parameters, optimizer states, environments, and recurrent states.

\begin{table}[htbp]
\centering
\caption{Training and method settings in \BenchName{}.}
\label{tab:hyperparams}
\small
\setlength{\tabcolsep}{4pt}
\renewcommand{\arraystretch}{1.18}
\begin{tabularx}{\linewidth}{@{}l P{0.41\linewidth} Y@{}}
\toprule
\textbf{Category} & \textbf{Parameter} & \textbf{Value} \\
\midrule
\multirow{6}{*}{Training} & Craftax frames per seed (\CR{}, \DR{} / \DI{}) & 240,058,368 / 160,038,912 \\
& MinAtar frames per seed & 135,032,832 \\
& Parallel environments (Craftax / MinAtar) & 256 / 128 \\
& Rollout length & 32 steps \\
& Epochs / minibatches (main PQN) & 2 / 4 \\
& Epochs / minibatches (option PQNs) & 1 / 1 \\
\midrule
\multirow{9}{*}{PQN} & LSTM layers / hidden units & 1 / 256 \\
& Craftax encoder & 2 fully connected layers \\
& MinAtar encoder & 2 convolutional layers and a projection \\
& Optimizer / initial learning rate & RAdam / $3 \times 10^{-4}$ \\
& Discount / TD($\lambda$) trace parameter & 0.99 / 0.65 \\
& Craftax $\epsilon$ (\TIL{}, \CIL{}) & $1.0 \to 0.005$ over first 10\% of each phase \\
& MinAtar $\epsilon$ (\TIL{}, \CIL{}) & $1.0 \to 0.01$ over first 50\% of each phase \\
& Training $\epsilon$ (\LL{}) & 0.01 throughout \\
& Greedy evaluation $\epsilon$ / horizon & 0 / 1,000 steps \\
\midrule
\multirow{4}{*}{Options} & Options in the main grid & 8 \\
& Option initiation when inactive & Probability $\epsilon$ \\
& Termination probability / duration cap & 0.2 per step / 8 steps \\
& DCEO representation dimension & 5 (4 signed direction pairs) \\
\midrule
\multirow{7}{*}{CL} & EWC penalty coefficient & 100 \\
& EWC importance decay & 1.0 \\
& CB replacement probability per encoder unit & 0.2 \\
& CB interval / total stream updates & 0.05 \\
& CB warm-up / total stream updates & 0.10 \\
& PackNet fraction of free kernel weights retained & 0.35 \\
& Replay reservoir capacity / sampling batch size & 10,000 / 64 \\
\midrule
DIAYN & Discriminator hidden layers / units per layer & 2 / 128 \\
\bottomrule
\end{tabularx}
\end{table}

\paragraph{EWC and Replay.}
Our EWC implementation approximates diagonal Fisher importance from the sensitivity of action values to parameter changes without requiring a policy likelihood. At consolidation, it samples 32 environment trajectories without replacement from a 32-step rollout, differentiates each executed action's Q-value through the recurrent sequence, squares each parameter gradient, and averages across timesteps and trajectories. The resulting importance is added to the prior estimate with unit decay, anchoring the quadratic penalty at the current parameters. Replay restores the stored recurrent state, previous action, and applicable task input while applying the stored valid-action mask in the loss. All main comparisons use the default EWC penalty of 100, unit replay-loss weight, and a 10,000-entry reservoir; sensitivity to regularization strength and memory capacity lies outside the present grid.

\paragraph{Random encoder-unit replacement.}
Over a stream of $U$ rollout updates, CB first samples encoder units at $\lfloor0.10U\rfloor$ updates and repeats every $\lfloor0.05U\rfloor$ updates. Each unit is selected independently with probability 0.2; for every selected unit, CB reinitializes incoming kernel weights, zeros outgoing kernel weights, and clears the corresponding optimizer moments.

\paragraph{\MINATAR{} interface.}
Native observations contain four channels for Breakout, seven for Freeway, six for Space Invaders, and four for Asterix, which are zero-padded to eight channels for the shared encoder. Table~\ref{tab:minatar_action_slots} lists the action semantics across the five shared output slots. Freeway enforces a 1,000-step episode limit. Both \TIL{} architectures receive the phase identifier, and the multi-head variant reuses four game-specific output heads across the nine phases.

\begin{table}[htbp]
\centering
\caption{Actions available in each \MINATAR{} game, with dashes marking masked output slots. Breakout and Freeway share a mask while mapping slots 1 and 2 to different movement axes. Every revisit uses the same mapping.}
\label{tab:minatar_action_slots}
\small
\begin{tabular}{lccccc}
\toprule
Game & Slot 0 & Slot 1 & Slot 2 & Slot 3 & Slot 4 \\
\midrule
Breakout       & No-op & Left & Right & --    & --   \\
Freeway        & No-op & Up   & Down  & --    & --   \\
Space Invaders & No-op & Left & Right & Fire  & --   \\
Asterix        & No-op & Left & Up    & Right & Down \\
\bottomrule
\end{tabular}
\end{table}

\paragraph{Craftax reward sequences.}
Both reward streams start in the Overworld and run for twelve phases with a nominal budget of 20M frames per phase per seed. In the \CR{} stream, each phase adds one achievement while keeping all earlier targets active: Collect Wood, Place Table, Make Wood Pickaxe, Collect Stone, Collect Coal, Make Wood Sword, Defeat Zombie, Place Stone, Defeat Skeleton, Make Stone Pickaxe, Make Stone Sword, and Place Furnace. In the \DR{} stream, only one achievement earns reward per phase: Collect Wood, Collect Sapling, Collect Drink, Eat Cow, Place Plant, Eat Plant, Wake Up, Collect Stone, Place Table, Collect Coal, Make Wood Pickaxe, and Make Wood Sword. Each newly unlocked active target yields one reward. Episodes terminate upon completing the active target in the \DR{} stream and upon completing all active targets in the \CR{} stream.

\paragraph{Craftax environment shifts.}
The \DI{} stream retains the original Craftax reward function while advancing the starting floor across eight phases in order of increasing difficulty: Overworld, Dungeon, Gnomish Mines, Sewers, Vaults, Troll Mines, Fire, and Ice. Episodes allow travel between floors throughout training and evaluation.

\paragraph{Compute footprint.}
All jobs ran on NVIDIA L40S GPUs (48\,GB), with five seeds sharing one GPU; Table~\ref{tab:codex_compute} reports median wall-clock seconds per million primary training frames per seed. Under boundary-aware EWC, each consolidation adds $32N$ transitions per seed across $N$ parallel environments once per phase (including the last), totaling 98,304 additional transitions on either twelve-phase Craftax stream, 65,536 on the \DI{} stream, and 36,864 on \MINATAR{}, whereas \LL{} EWC estimates importance from the current rollout. Each phase endpoint evaluates all $K$ tasks for up to 1,000 steps per environment, adding up to $1{,}000NK^2$ evaluation transitions per seed. Across the 12 main configurations per method, median wall-clock times per million primary frames per seed are 39.6 seconds for PQN, 59.0 for DCEO, 60.2 for DIAYN, and 59.8 for METRA (PackNet and SupSup have four configurations each because they require phase identifiers).

\begin{table}[htbp]
\centering
\setlength{\tabcolsep}{8pt}
\renewcommand{\arraystretch}{1.18}
\small
\caption{Median elapsed seconds divided by millions of primary frames per seed. Elapsed time covers the entire five-seed job on one GPU, including evaluation and auxiliary updates. $n$ counts configurations.}
\label{tab:codex_compute}
\begin{tabular}{lc}
\toprule
Method & Wall-clock / 1M steps (s) \\
\midrule
PQN & 39.6 ($n=12$) \\
EWC & 40.9 ($n=12$) \\
CB & 39.5 ($n=12$) \\
PackNet & 39.3 ($n=4$) \\
SupSup & 50.3 ($n=4$) \\
Replay & 40.3 ($n=12$) \\
DCEO & 59.0 ($n=12$) \\
DIAYN & 60.2 ($n=12$) \\
METRA & 59.8 ($n=12$) \\
\bottomrule
\end{tabular}
\end{table}

\subsection{EWC Consolidation During \LL{} \MINATAR{} Training}
\label{app:ewc_clock}

Under \LL{} \MINATAR{} training, EWC estimates parameter importance from the current rollout whenever the completed update count reaches a positive multiple of 1,024. Because each update collects 32 steps across 128 environments, the first consolidation occurs after 4,194,304 frames per seed. The update counter runs continuously across all nine phases (3,663 updates per phase), yielding 32 scheduled consolidations over 32,967 updates, with all eight game switches falling between consecutive consolidations.

\subsection{Success by Target on the \DR{} Stream}
\label{app:dr_targets}

Table~\ref{tab:dr_target_success} compares \TIL{} and \CIL{} PQN across all twelve \DR{} targets under matched boundary schedules. On Wake Up, both regimes achieve 100\% \EndOfPhaseReturn, whereas \FinalReturn drops from 23.4\% without the phase identifier to 4.0\% with it.

\begin{table}[htbp]
\centering
\caption{PQN success rates (\%) on each \DR{} target, ordered by phase. Each entry is the five-seed mean. Phase end evaluates target $i$ immediately after phase $i$ ($R_{i,i}$), and final evaluates the same target after phase 12 ($R_{12,i}$); the two coincide for Make Wood Sword.}
\label{tab:dr_target_success}
\small
\begin{tabular}{lrrrr}
\toprule
 & \multicolumn{2}{c}{Task-aware} & \multicolumn{2}{c}{Task-unaware} \\
\cmidrule(lr){2-3}\cmidrule(lr){4-5}
Target & Phase end & Final & Phase end & Final \\
\midrule
Collect Wood      &  99.8 & 15.8 &  99.8 & 10.7 \\
Collect Sapling   & 100.0 & 10.1 & 100.0 & 18.0 \\
Collect Drink     &  97.1 &  6.3 &  97.7 &  2.3 \\
Eat Cow           &  99.2 &  1.1 &  98.8 &  0.4 \\
Place Plant       & 100.0 &  0.0 & 100.0 &  5.7 \\
Eat Plant         &   0.0 &  0.0 &   0.0 &  0.0 \\
Wake Up           & 100.0 &  4.0 & 100.0 & 23.4 \\
Collect Stone     &   0.0 &  0.0 &   0.0 &  0.0 \\
Place Table       &  62.0 &  6.2 &  78.7 &  0.2 \\
Collect Coal      &   0.0 &  0.0 &   0.0 &  0.0 \\
Make Wood Pickaxe &   0.9 &  0.0 &   1.1 &  0.0 \\
Make Wood Sword   &   0.4 &  0.4 &   0.0 &  0.0 \\
\bottomrule
\end{tabular}
\end{table}

\section{Training Curves}
\label{app:curves}

Figures~\ref{fig:training_curves}--\ref{fig:training_curves_es} plot online training returns under each method's exploration policy across all four streams and three regimes. Curves show the IQM across seeds at each time point, and shaded bands show pointwise 95\% intervals obtained by resampling seeds, averaging the central half of ordered seed values with fractional weight at the trim boundaries. Craftax curves use trailing 250,000-frame averages within each phase and enumerate all $5^5$ seed draws, whereas \MINATAR{} curves use the episode windows defined in Appendix~\ref{app:metrics} with 1,000 bootstrap draws. Vertical lines mark phase switches.


\begin{figure}[p]
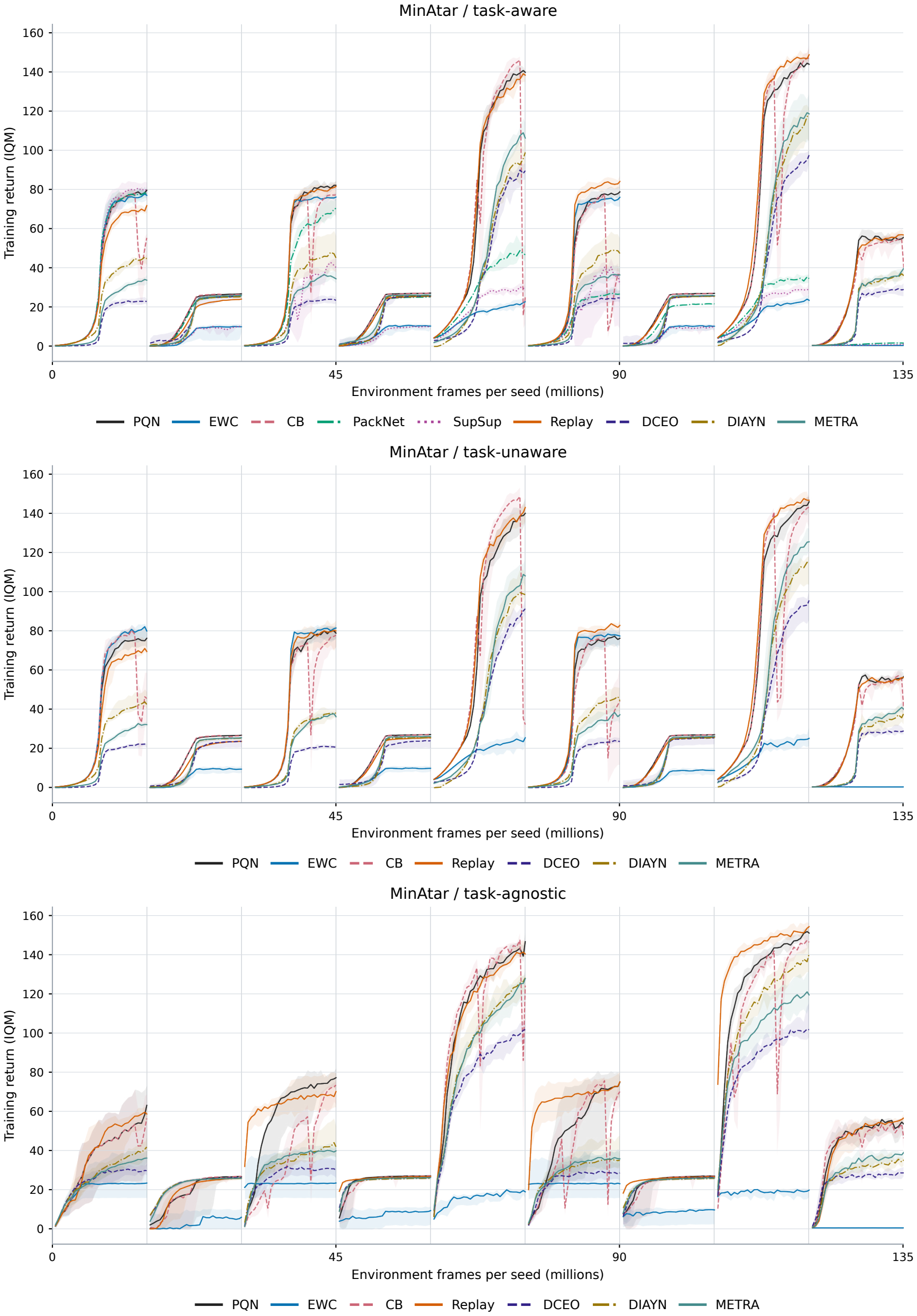

\centering
\SBfirstcurve{1}
\SBfirstcurve{2}
\SBfirstcurve{3}
\caption{\MINATAR{} training returns under the \TIL{}, \CIL{}, and \LL{} protocols (top to bottom). Phases follow the 1-2-1-2-3-1-2-3-4 sequence: Breakout (1), Freeway (2), Breakout (1), Freeway (2), Space Invaders (3), Breakout (1), Freeway (2), Space Invaders (3), and Asterix (4).}
\label{fig:training_curves}
\end{figure}

\begin{figure}[p]
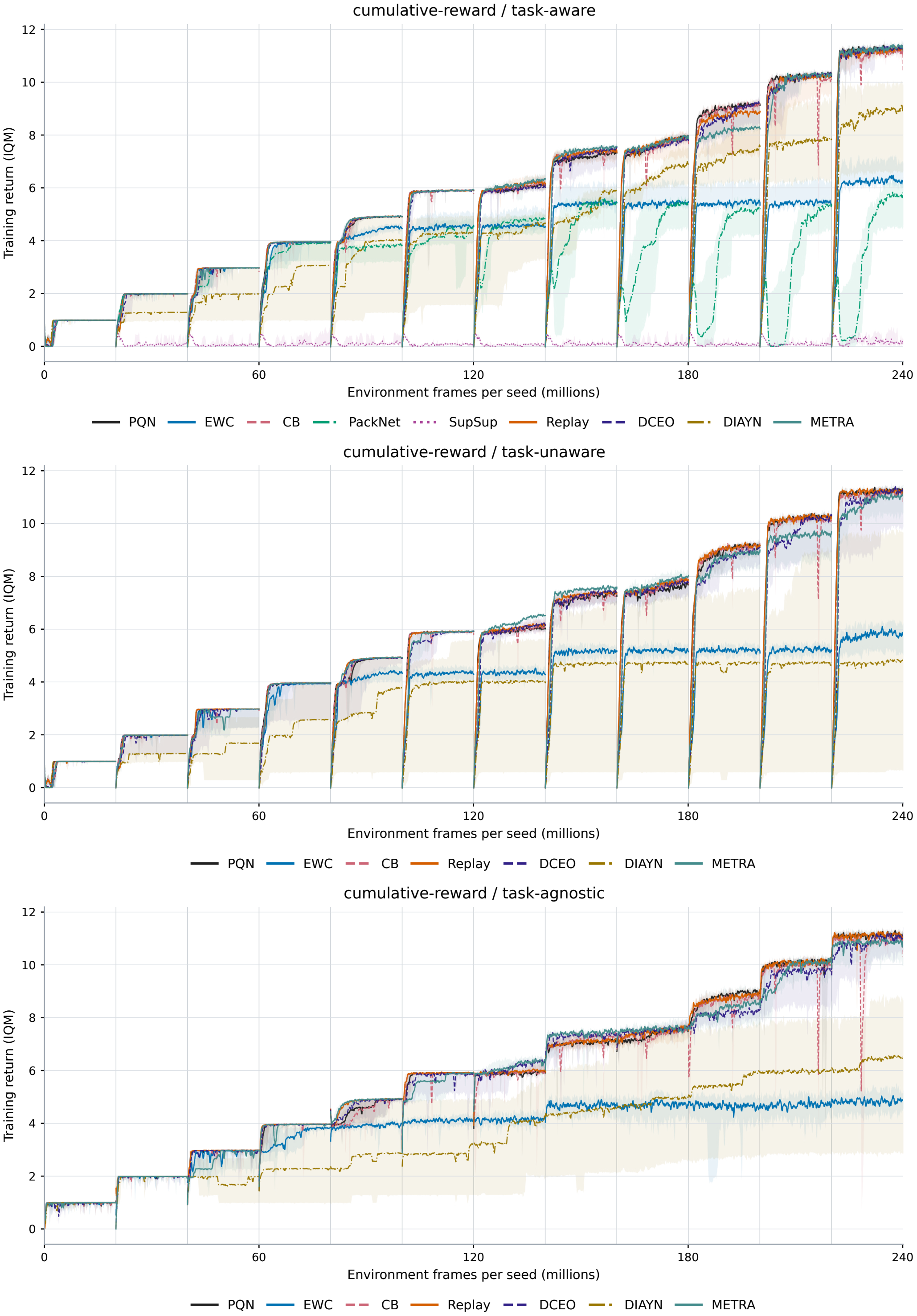

\centering
\SBcurve{4}
\SBcurve{5}
\SBcurve{6}
\caption{Training returns on the \CR{} Craftax stream under the \TIL{}, \CIL{}, and \LL{} protocols (top to bottom). Earlier crafting and combat objectives remain active as the active set expands.}
\label{fig:training_curves_cr}
\end{figure}

\begin{figure}[p]
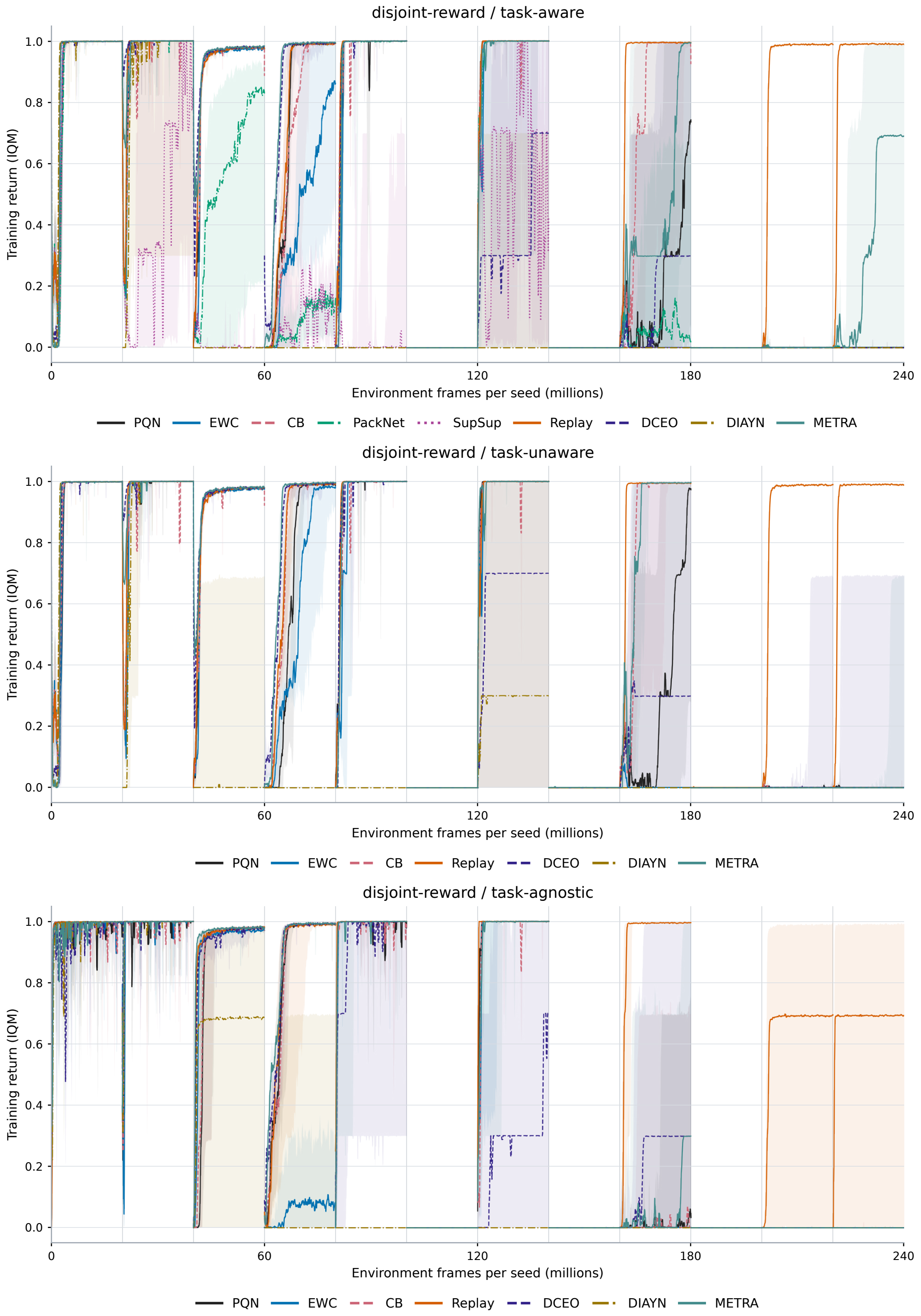

\centering
\SBcurve{7}
\SBcurve{8}
\SBcurve{9}
\caption{Training returns on the \DR{} Craftax stream under the \TIL{}, \CIL{}, and \LL{} protocols (top to bottom). Each phase rewards a single achievement.}
\label{fig:training_curves_dr}
\end{figure}

\begin{figure}[p]
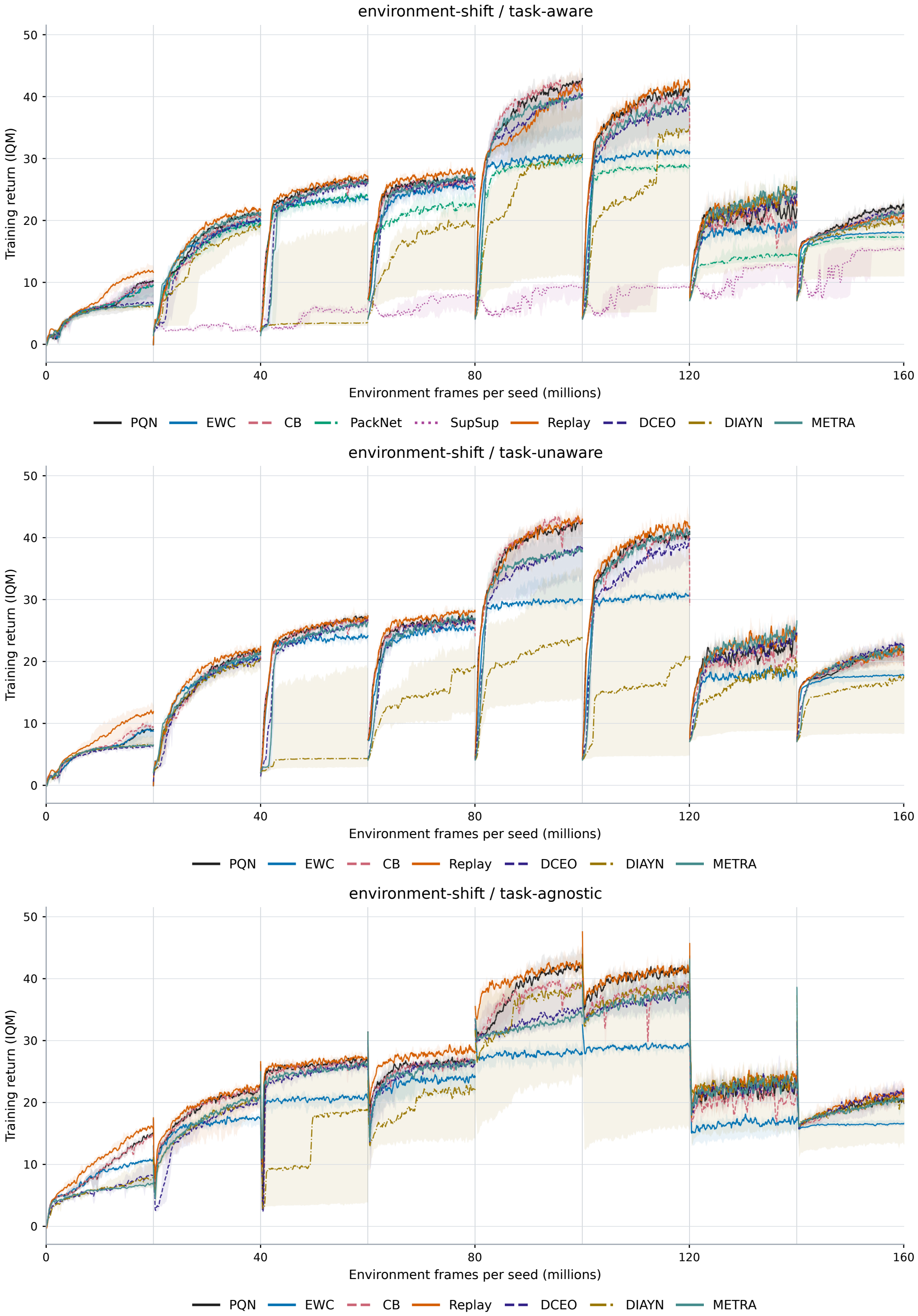

\centering
\SBcurve{10}
\SBcurve{11}
\SBcurve{12}
\caption{Training returns on the \DI{} Craftax stream under the \TIL{}, \CIL{}, and \LL{} protocols (top to bottom). The original Craftax reward applies across the eight starting floors from Overworld to Ice.}
\label{fig:training_curves_es}
\end{figure}

\clearpage
\endgroup
\end{document}